\documentclass[10pt,twocolumn,letterpaper]{article}

\usepackage[pagenumbers]{cvpr}

\usepackage{cuted} %

\usepackage{currfile} %

\usepackage{caption} %
\usepackage{microtype}

\renewcommand{\paragraph}[1]{\vspace{3pt plus 1pt}\noindent\textbf{#1}\hskip 0.5em}

\newcommand{\note}[1]{{\color{red}[#1]}}
\definecolor{missingpurple}{RGB}{128,0,170}
\newcommand{\missing}[1]{{\color{missingpurple}[#1]}}

\newcommand{\supp}[1]{the supplementary material}
\usepackage{multirow}
\usepackage{colortbl}
\ifdefined\hidenotes \renewcommand{\note}[1]{}\fi
\renewcommand{\dbltopfraction}{0.9}

\usepackage{placeins}

\makeatletter\g@addto@macro\normalsize{\setlength{\abovedisplayskip}{5pt plus 2pt minus 2pt}\setlength{\belowdisplayskip}{5pt plus 2pt minus 2pt}\setlength{\abovedisplayshortskip}{2pt plus 1pt}\setlength{\belowdisplayshortskip}{3pt plus 1pt minus 1pt}}\makeatother

\definecolor{okblue}{HTML}{0072B2}\definecolor{okorange}{HTML}{E69F00}
\colorlet{gain}{okblue!22}\colorlet{loss}{okorange!38}

\usepackage{amsmath,amssymb}
\usepackage{dsfont}
\usepackage{booktabs,array}
\usepackage{tikz}
\usetikzlibrary{arrows.meta,positioning,decorations.pathreplacing}

\newcommand{\cP}{\mathcal P}
\newcommand{\cX}{\mathcal X}
\newcommand{\cZ}{\mathcal Z}

\newcommand{\cL}{\mathcal L}
\newcommand{\cT}{\mathcal T}

\newcommand{\cN}{\mathcal N_{\cP}}
\newcommand{\Id}{\mathrm{Id}}

\newcommand{\one}{\mathbf 1}
\newcommand{\T}{^{\top}}
\newcommand{\ind}{\mathds 1}

\definecolor{cvprblue}{rgb}{0.21,0.49,0.74}
\usepackage[pagebackref,breaklinks,colorlinks,allcolors=cvprblue]{hyperref}

\title{BeliefTAP: Point Tracking under Identity Ambiguity with a Tracker-Agnostic Learnable Belief Filter}

\author{
Mariona Jaramillo-Civill \qquad Bishoy Galoaa \qquad Sarah Ostadabbas \qquad Pau Closas\\
Northeastern University, Boston, MA, USA
}

\begin{document}
\twocolumn[{\renewcommand\twocolumn[1][]{#1}\maketitle\begin{center}
\includegraphics[width=\textwidth]{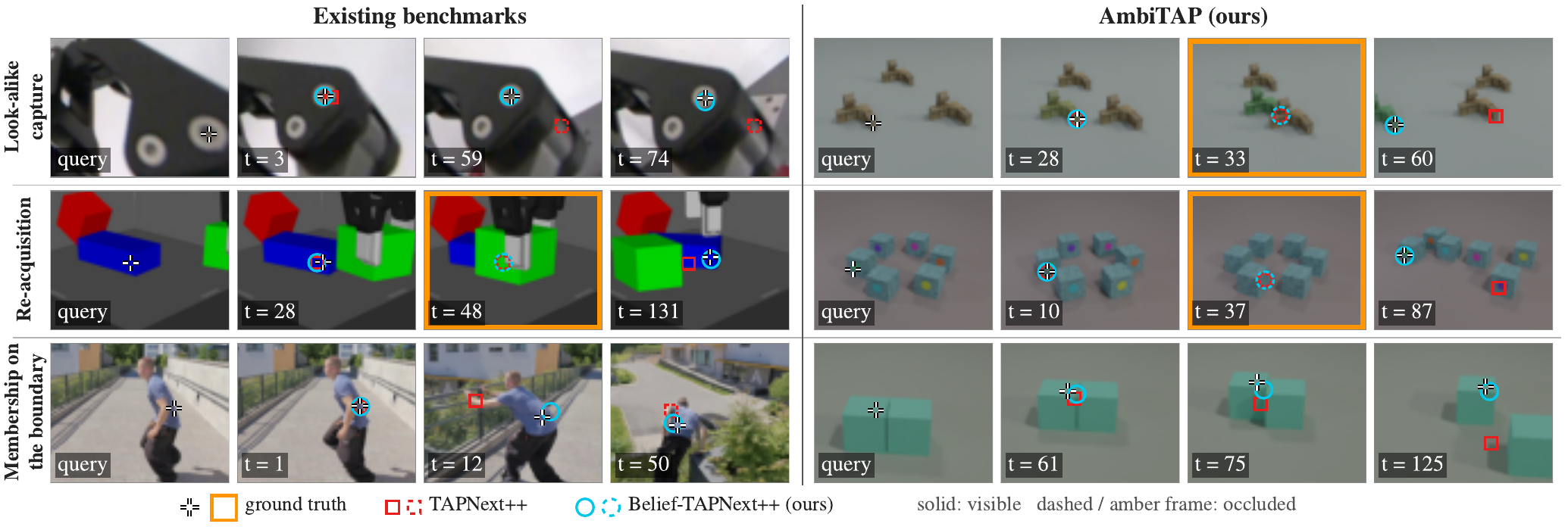}
\captionof{figure}{\textbf{Identity ambiguity on existing benchmarks and in AmbiTAP, our suite}, one query per ambiguity type: look-alike capture, re-acquisition and membership on the boundary. \emph{Candidates} are the points that match the query's appearance as well as the target does, and \emph{look-alikes} are the candidates other than the target. TAPNext++ commits to one candidate per frame, either the target or a look-alike, and in these examples ends on a look-alike. Belief-TAPNext++, our filter BeliefTAP on top of the same frozen tracker, stays on the target by keeping all candidates and propagating them over time instead of committing to one.}
\label{fig:teaser}
\end{center}
\vspace{0.2em}
}]
\begin{abstract}
Point trackers lose the identity of the queried point when several points match it about equally well, because they commit to one candidate per frame. We define this identity ambiguity as non-unique feature correspondence, with three types: look-alike capture, re-acquisition after occlusion and membership on the boundary between surfaces. We introduce AmbiTAP, a synthetic suite that isolates each type, and show that four state-of-the-art trackers lose identity although the target is among the candidates in most frames. We propose BeliefTAP, a tracker-agnostic differentiable belief filter on top of any frozen tracker: a Bayes filter over position and visibility on a grid keeps the tracker's point and the candidates of a cost volume as weighted hypotheses, a learned motion model propagates the belief and a set transformer weighs the measurements, so that evidence accumulates online until it decides. Trained end to end with exact backpropagation through time, BeliefTAP closes 16 to 31\,\% of each tracker's gap to an oracle that picks the best of these hypotheses in every frame, pooled over in- and out-of-distribution settings of AmbiTAP, and on existing benchmarks never used for training it raises $\delta^{16}$ by up to 6.2\,pp, closing up to 36\,\% of the oracle gap on ambiguous frames, without retraining the tracker.
\end{abstract}

\section{Introduction}
\label{sec:intro}

Keeping the identity of a queried point on an object's surface is the defining requirement of tracking any point (TAP) through video~\cite{doersch2022tapvid}, which supports a growing range of downstream applications, including robotics~\cite{vecerik2024robotap}, 3D tracking~\cite{galoaa2026look,koppula2024tapvid3d,xiao2024spatialtracker}, 4D reconstruction~\cite{wang2025shapeofmotion} or video generation~\cite{geng2025motionprompting}. These applications require more than locating a visually similar point in each frame: they require following the same physical point over time. When a tracker switches to a different point, even one with nearly identical appearance, the resulting trajectory may look plausible while no longer representing the queried target.

Despite the fast improvement of point trackers, which now track points over long videos and through occlusions~\cite{harley2022pips,doersch2023tapir,doersch2024bootstap,karaev2024cotracker3,zholus2025tapnext,aydemir2025trackon2,tapnextpp}, they still fail under \emph{identity ambiguity}, which occurs when several candidates match the query's appearance and each is a plausible target. This happens because a tracker commits to one candidate per frame and carries a state to the next one, such as a recurrent state, a memory or the previous track. Once it commits to a look-alike in an ambiguous frame, that state favors the look-alike in later frames. With the other candidates discarded, later frames cannot be weighed against them, even when the accumulated evidence would favor the target (\cref{fig:teaser}).

Several recent works already recognize failures of this kind, each describing them in the terms of its own method: BootsTAP cannot handle duplicated or rotationally symmetric objects ``where the actual correspondence is ambiguous''~\cite{doersch2024bootstap}, LocoTrack notes that local correlation struggles to differentiate points among co-occurring objects~\cite{cho2024locotrack} and Track-On struggles to distinguish points on instances with similar appearances~\cite{aydemir2025trackon}. The recent TAPNext++ lists motion ambiguities and occluders among its open problems and measures re-detection after occlusion~\cite{tapnextpp}. Yet, to our knowledge, no work defines identity ambiguity in point tracking or measures how often trackers lose identity under it.

We define identity ambiguity as non-unique feature correspondence: in a single frame, more than one physical point matches the query as well as the target does. We distinguish three types by where the look-alike lies, what remains of the target's motion history and which evidence can resolve them: \emph{look-alike capture}, \emph{re-acquisition} and \emph{membership on the boundary} (\cref{sec:ambiguity,fig:teaser}). Existing benchmarks contain failures of each type but are not built to isolate them, so we introduce AmbiTAP, a physically plausible synthetic suite that stress-tests state-of-the-art trackers on each type, including objects and scene types not seen in training (\cref{sec:benchmark}). Four state-of-the-art trackers resolve some types and lose identity on others (\cref{sec:exp:filter}).

Our key insight is that a tracker should not commit to a single trajectory while the evidence supports several, but keep every plausible candidate with a weight until later frames decide. To this end, we propose BeliefTAP, a tracker-agnostic differentiable belief filter learned end to end on top of any frozen tracker (\cref{sec:method}). The tracker gives a temporally consistent point but commits to one candidate and a cost volume gives several candidates but no association over time. Instead of choosing a candidate in every frame, a Bayes filter over position and visibility on a grid accumulates the evidence for all of them over time. A learned motion model carries the belief from one frame to the next and a set transformer weighs each frame's candidates through a likelihood of the probabilistic data association form~\cite{barshalom1975tracking}. The evidence accumulated over past frames can thus resolve, online, a correspondence that is not unique in the current frame, whenever that evidence tells the candidates apart.

We validate our tracker-agnostic approach on four state-of-the-art trackers, with the same filter design for all of them and only its input features adapted to each tracker. On AmbiTAP, the filter recovers identity that every tracker loses, both in and out of distribution, at little cost where the trackers already resolve it (\cref{sec:exp:filter}). On existing benchmarks never used for training, it raises identity accuracy on RoboTAP and PointOdyssey, including on the frames labeled as ambiguous (\cref{sec:exp:real}).

Our contributions are:
\begin{enumerate}[label=(\roman*),leftmargin=*,itemsep=1pt]
  \item a definition of identity ambiguity in TAP as non-unique feature correspondence, with three types: \emph{look-alike capture}, \emph{re-acquisition} after occlusion and \emph{membership on the boundary}. To measure it, we label ambiguous frames and events automatically and define metrics of identity loss and recovery (\cref{sec:ambiguity});
  \item AmbiTAP, a synthetic suite that we will release and that isolates each of the three ambiguity types, with out-of-distribution objects and scene families, and an analysis of where four state-of-the-art trackers lose identity (\cref{sec:benchmark,sec:exp:filter});
  \item BeliefTAP, a tracker-agnostic differentiable belief filter that accumulates evidence over time for the candidates of a frozen tracker and a cost volume, recovering identity on AmbiTAP, in and out of distribution, and raising identity accuracy on existing benchmarks never used for training (\cref{sec:method,sec:exp:filter,sec:exp:real}).
\end{enumerate}

\section{Related Work}
\label{sec:related}

\paragraph{Point trackers.}
Given a query point, a point tracker predicts its position and visibility in every frame of the video~\cite{doersch2022tapvid}. Cost-volume trackers, such as TAPIR, BootsTAPIR and LocoTrack, match the query against each frame and refine the best match over time~\cite{doersch2023tapir,doersch2024bootstap,cho2024locotrack}. Windowed-regression trackers, such as PIPs, CoTracker3 and AllTracker, regress tracks over a window of frames~\cite{harley2022pips,karaev2024cotracker3,harley2025alltracker}. Autoregressive trackers, such as TAPNext, BootsTAPNext and TAPNext++, predict the next location from a recurrent state~\cite{zholus2025tapnext,tapnextpp}. Track-On2 re-ranks its top candidates with a memory of past frames and TAPTRv3 refines a point query frame by frame with attention over past frames~\cite{aydemir2025trackon2,qu2024taptrv3}. A tracker estimates each frame either from the whole video (offline) or from past frames only (online): the causal variants of TAPIR and BootsTAPIR, the TAPNext trackers, Track-On2 and TAPTRv3 run online, CoTracker3-online and AllTracker run with a fixed lag and the others run offline. We focus on online and fixed-lag trackers, for their relevance to robotics and other streaming applications, and run our filter on them (\cref{sec:exp:setup}). All of them commit to one candidate per frame, even when the evidence supports several, and carry that choice into the next frame through their state. The confidence some of them output scores only the chosen candidate and is not a distribution over the others. Track-On2 keeps several candidates but outputs one and GenPT samples several trajectories and selects among them with a best-first search guided by its own confidence~\cite{tesfaldet2025genpt}. Both output a single track, and neither formalizes identity ambiguity. In contrast, our filter keeps every plausible candidate with a weight until later frames decide.

\paragraph{Datasets and metrics.}
TAP-Vid defined the task and its metrics on Kubric and real videos~\cite{doersch2022tapvid,greff2022kubric}. Its definition requires the query to be unambiguous only in the query frame, so a point may become ambiguous later, but its real annotations mostly avoid that case, since they are restricted to textured, salient points. Later datasets added long synthetic sequences with annotations under occlusion~\cite{zheng2023pointodyssey}, robotic manipulation, where distractors similar to the manipulated object are a known cause of failure~\cite{vecerik2024robotap} and egocentric video, where head motion takes points out of view and back~\cite{darkhalil2025egopoints}. Beyond overall accuracy, recent metrics score whether a tracker finds a point again after it is hidden: EgoPoints after it leaves the view~\cite{darkhalil2025egopoints}, ITTO by how often a point reappears~\cite{itto2025} and TAPNext++ with AJ$_{RD}$, which restricts Average Jaccard, the joint score of position and visibility, to the frames after it reappears~\cite{tapnextpp}. These metrics cover only re-acquisition and do not separate losing a point to a look-alike from other failures, and no metric isolates look-alike capture or membership on the boundary. AmbiTAP isolates each of the three types (\cref{sec:benchmark}). Since labeling real tracks is costly, real training data is scarce~\cite{doersch2022tapvid,darkhalil2025egopoints}. We therefore also train with the semi-synthetic K-EPIC videos~\cite{darkhalil2025egopoints}, whose real backgrounds help narrow the gap between synthetic and real data.

\paragraph{Data association and differentiable belief filters.}
When several measurements could come from the target, radar and multi-target tracking weigh several measurements instead of committing to one: probabilistic data association (PDA) weighs each measurement by the probability that it comes from the target~\cite{barshalom1975tracking} and multiple hypothesis tracking (MHT) keeps a tree of association hypotheses over time, pruning and merging them as it goes~\cite{reid1979mht}. In robot state estimation, differentiable filters learn a Bayes filter end to end, either on a grid~\cite{jonschkowski2016histogram} or with particles, whose usual resampling step is not differentiable~\cite{jonschkowski2018dpf}. Our filter brings data association to point tracking: it weighs each frame's candidates with a likelihood of the PDA form, with its terms predicted by a set transformer, and keeps the posterior on a grid, so each candidate keeps its own mode. A learned motion model propagates this belief and the grid covers position and visibility only, a reduced state that any tracker can measure, which makes the filter tracker-agnostic. With no pruning or resampling, it accumulates evidence for every candidate online, so later frames can still favor a candidate that an earlier frame ranked lower, and it is learned end to end with exact gradients.

\section{Identity Ambiguity in Point Tracking}
\label{sec:ambiguity}

\paragraph{Identity ambiguity.}
\label{sec:amb:def}
We define \emph{identity ambiguity} as non-unique feature correspondence: in a single frame, more than one physical point matches the query about as well as the queried point, the \emph{target}, does. We call these points the \emph{candidates}, and the candidates other than the target the \emph{look-alikes}. For example, two boxes whose marks differ only in shape cross behind a wall (second row of~\cref{fig:suite}): when they reappear, both match the query about equally well, and only the marks can tell them apart. Over several frames, small differences in local context, motion consistency or viewpoint can resolve the ambiguity: a tracker that commits to one candidate discards these cues, whereas a belief over the candidates can accumulate them.

\paragraph{Three types.}
We distinguish three types by where the look-alike lies, what remains of the target's motion history and which evidence can resolve them (\cref{fig:teaser}). (a)~In \emph{look-alike capture}, a look-alike lies elsewhere in the frame while the target stays visible, so motion and appearance over time can tell them apart. (b)~In \emph{re-acquisition}, the target reappears after an occlusion or leaving the view, so its motion history is lost while hidden and only appearance can tell it from a look-alike. (c)~In \emph{membership on the boundary}, the query lies on the boundary between two similar surfaces that move together and only their later motion divergence tells which surface the point belongs to.

\paragraph{Labeling ambiguous frames.}
\label{sec:amb:rule}
To measure identity loss under ambiguity, we first label the ambiguous frames automatically, using only the point's ground truth and a cost volume, not ambiguity labels or any tracker's predictions. This labeling thus applies to existing benchmarks and to AmbiTAP, where the type of every clip is known by design and lets us validate it. We take as the candidates of a frame the five highest local maxima of BootsTAPIR's cost volume~\cite{doersch2024bootstap}, scored by cosine similarity. Let $C_\mathrm{gt}$ be the highest cost-volume value within 16\,px of the ground truth and $C_\mathrm{far}$ the highest candidate score beyond 16\,px.
\begin{itemize}[leftmargin=*,itemsep=0pt,topsep=1pt]
  \item \emph{Ambiguous frame:} a visible frame with $C_\mathrm{far} \ge C_\mathrm{gt} - \tau$, where $\tau = 0.05$.
  \item \emph{Re-acquisition event:} a reappearance after at least four hidden frames whose first or second frame is ambiguous.
  \item \emph{Look-alike event:} any other run of ambiguous frames that starts with two consecutive ones, or with one after a second candidate within 16\,px of the target has scored within $\tau$ of it, as on a boundary between similar surfaces.
\end{itemize}
Events end after four consecutive unambiguous visible frames or when the point is hidden. A query can contain several events, and a query with none is unambiguous. Membership is labeled as a look-alike event, since without ground truth on which surfaces move together the two cannot be told apart. The labels, the oracle and our filter share these candidates, so every tracker is judged against the same evidence.

\paragraph{Measuring identity loss.}
\label{sec:amb:metric}
Standard metrics average position accuracy over 1 to 16\,px and do not separate identity loss from small position errors. A tracker loses identity when its prediction lies on a look-alike instead of the target, and our labeling only counts look-alikes more than 16\,px away, so we measure \emph{identity accuracy} by $\delta^{16} = 100 \cdot |\{(n,t) \in \mathcal{V} : \|\hat p^n_t - g^n_t\| < 16\,\text{px}\}| \,/\, |\mathcal{V}|$, where $\mathcal{V}$ holds the frames after the query in which query $n$ is visible and $g^n_t$ is its ground-truth position. Its ceiling is the \emph{oracle}, the share of the frames in $\mathcal{V}$ on which the tracker's point or one of the five candidates lies within 16\,px. From their averages over videos we report \emph{identity recovery} (IR), the share of the oracle gap the filter closes, and \emph{error reduction} (ER), the net share of the tracker's misses it corrects,
\begin{equation}
  \mathrm{IR} = \frac{\delta^{16}_{\text{filter}} - \delta^{16}_{\text{tracker}}}{\delta^{16}_{\text{oracle}} - \delta^{16}_{\text{tracker}}},
  \qquad
  \mathrm{ER} = \frac{\delta^{16}_{\text{filter}} - \delta^{16}_{\text{tracker}}}{100 - \delta^{16}_{\text{tracker}}},
  \label{eq:ir}
\end{equation}
both at most 100\,\% and negative when the filter loses identity. Since re-acquisition is the one type that existing metrics target, we also report AJ$_{RD}$, the Average Jaccard over the frames after a point reappears~\cite{tapnextpp}. Refer to \supp{sec:supp:rule} for the details of the labeling, its validation on AmbiTAP and the metrics.

\section{AmbiTAP: A Suite to Stress-Test Identity Ambiguity}
\label{sec:benchmark}

\begin{figure}[t]
\centering
\includegraphics[width=\linewidth]{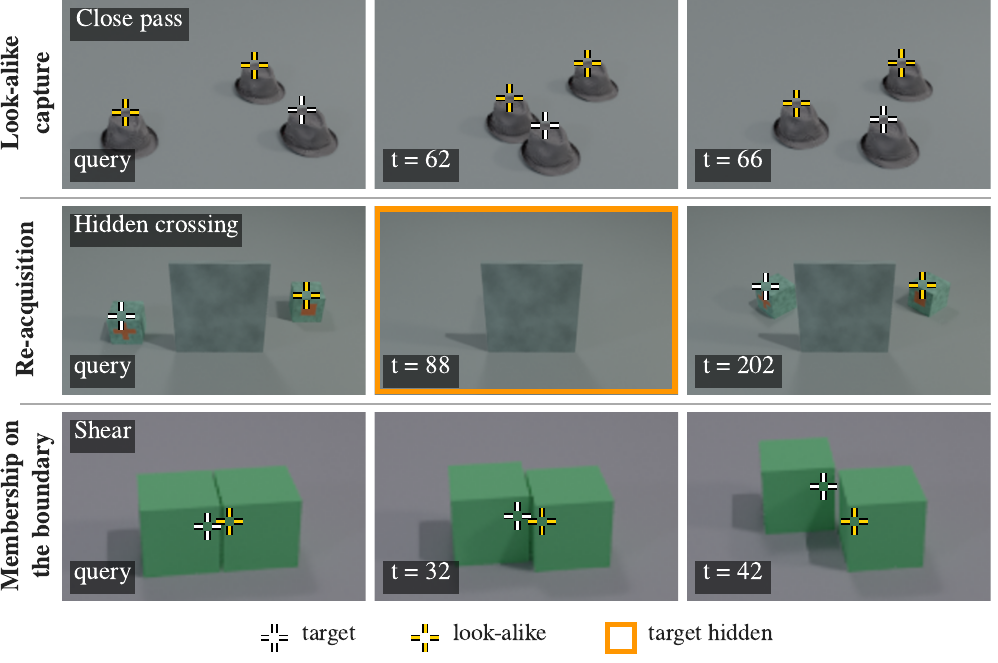}
\caption{\textbf{The three ambiguity types in AmbiTAP}, one family each, with the target (white) and its look-alikes (yellow) from the renderer's ground truth. Amber frame: the target is hidden. \emph{Close pass} (look-alike capture): identical scanned hats pass close, so motion and appearance over time can tell them apart. \emph{Hidden crossing} (re-acquisition): boxes with marks of different shape cross behind a wall, so only the marks tell them apart when they reappear. \emph{Shear} (membership on the boundary): two identical untextured boxes slide along each other and separate, so only their motion divergence tells the surfaces apart.}
\label{fig:suite}
\end{figure}

Existing benchmarks contain all three types of ambiguity but do not control which type a clip contains, so we render AmbiTAP, a synthetic suite, with Kubric~\cite{greff2022kubric} in which every clip is designed around one type. Each type has several \emph{families}, scene scripts that produce the ambiguity in different ways (\cref{fig:suite}). Scenes use either boxes or Google Scanned Objects~\cite{downs2022gso}, whose shapes and textures are harder and more varied than boxes, widen the training distribution and let us hold out objects from training. We use AmbiTAP to stress-test trackers, finding where they lose identity, and to train and test BeliefTAP. We will release AmbiTAP, with its videos, tracks, visibility, type labels and splits, together with its Kubric generator, our evaluation code and the code and weights of BeliefTAP.

AmbiTAP has 3,391 clips of 70 to 256 frames at 256$\times$256, with 12 queries each, in disjoint training, validation and test splits: AmbiTAP-train (1,508 clips), AmbiTAP-val (468) and AmbiTAP-Bench (1,415), the test split that we release as a benchmark. We test each type in three settings of physically plausible scenes: (a)~\emph{In-distribution} scenes use the training families and objects with new random seeds. (b)~\emph{Out-of-distribution (OOD) objects} use objects never used in training, so the shapes and textures are new while the families are known. (c)~\emph{OOD families} use families never used in training. Refer to \supp{sec:supp:suite} for every family, the plausibility checks and the counts.

\section{Method: BeliefTAP}
\label{sec:method}

\begin{figure*}[t]
\centering
\includegraphics[width=\textwidth]{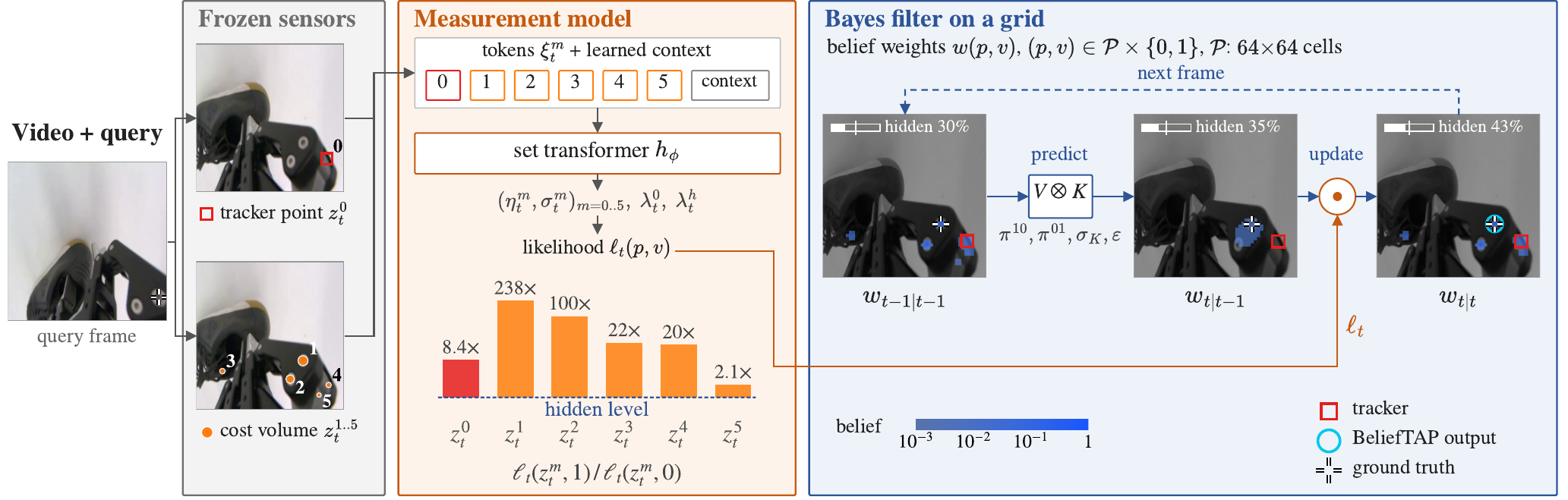}
\caption{\textbf{Overview of the method.} At every frame, two frozen sensors give six measurements: the tracker's point $z_t^0$ (red, here TAPNext++) and the five cost-volume candidates $z_t^{1..5}$ (orange). A set transformer $h_\phi$ outputs the parameters of the likelihood $\ell_t$. Bars: the likelihood $\ell_t(z_t^m, 1)$ that the point is at measurement $m$ and visible, relative to the hidden level $\ell_t(\cdot, 0)$ (log scale). The Bayes filter predicts the belief with the motion model $V \otimes K$ and multiplies it by $\ell_t$, so \textbf{every candidate keeps its weight and evidence accumulates over frames}. In this RoboTAP query, the tracker has committed to the wrong point, whereas the belief still holds the target, so BeliefTAP's output (cyan) stays on it.}
\label{fig:scheme}
\end{figure*}

BeliefTAP is a tracker-agnostic, differentiable belief filter that runs on top of a frozen point tracker and a cost volume (\cref{fig:scheme}). The filter's likelihood is a set transformer over each frame's measurements. The likelihood and the motion model are trained jointly, end to end through the filter and across all frames, by backpropagating the exact gradient through time. The tracker and the cost volume stay frozen.

The filter keeps a belief over the position and visibility of the point on a grid and updates it, frame by frame, with the measurements of these two sensors. Each candidate remains a weighted hypothesis until later frames confirm or reject it (\cref{fig:qual}). Reducing the state to position and visibility lets any tracker measure it without retraining and keeps it small enough for the grid to hold the posterior of the model exactly.

\paragraph{State and measurements.}
\label{sec:method:state}
The state is the grid cell and visibility of the point, $x_t = (p_t, v_t) \in \cX = \cP \times \{0,1\}$ with $\cP = \{0,\dots,G-1\}^2$. Each frame gives six measurements $\cZ_t = \{(z^m_t, \xi^m_t)\}$, $m = 0,\dots,5$: the tracker's point ($m=0$) and the five candidates, each with a position $z^m_t$ and features $\xi^m_t$, the tracker's confidences or the candidate's cost-volume scores. We assume a Markov state and measurements that depend only on the current state. Since the state is discrete, the belief is a weighted sum of point masses on the cells, $p(x_t \mid \cZ_{1:t}) = \sum_{x \in \cX} w_{t|t}(x)\, \delta(x_t - x)$, so filtering reduces to predicting and updating the weights $w_{t|t}$, which start on the four visible cells around the query.

\paragraph{Prediction.}
\label{sec:method:predict}
If visibility changes independently of position, the transition factorizes into a visibility chain $V$ and a position kernel $K$,
\begin{gather}
  w_{t|t-1} = (V \otimes K)\, w_{t-1|t-1}, \qquad
  V = \begin{pmatrix} 1 - \pi^{01} & \pi^{10} \\ \pi^{01} & 1 - \pi^{10} \end{pmatrix}, \nonumber\\
  K(d) = (1-\varepsilon)\, \cN(d; 0, \sigma_K^2 \Id) + \frac{\varepsilon}{|\cP|},
  \label{eq:predict}
\end{gather}
where $w_{t|t-1}$ stacks the weights of all states, $K$ is the matrix of $K(p - p')$, the probability of moving from cell $p'$ to cell $p$, and $V$ changes visibility with probabilities $\pi^{10}$ (visible to hidden) and $\pi^{01}$ (hidden to visible). $K$ is a Gaussian random walk with a small probability $\varepsilon$ of a uniform jump. At re-acquisition, a target that reappears far away can still be found, since the jump keeps mass on every cell.

\paragraph{Update with a learned data-association likelihood.}
\label{sec:method:update}
The update $w_{t|t}(x) \propto \ell_t(x)\, w_{t|t-1}(x)$ weighs the prediction by a likelihood that mixes over which measurement, if any, comes from the point,
\begin{gather}
  \ell_t(p,1) = \frac{\lambda^0_t}{|\cP|} + \sum_{m=0}^{5} \eta^m_t\, \cN\big(p; z^m_t, (\sigma^m_t)^2 \Id\big), \nonumber\\
  \ell_t(p,0) = \frac{\lambda^h_t}{|\cP|}.
  \label{eq:lik}
\end{gather}
Component $m$ stands for the case that measurement $m$ is the point, with weight $\eta^m_t$ and width $\sigma^m_t$, the floor $\lambda^0_t$ covers a visible point that no measurement hits, and the uniform hidden layer, with level $\lambda^h_t$, sets how much mass moves to hidden. With these parameters tuned by hand, this is the likelihood of probabilistic data association~\cite{barshalom1975tracking}. Our filter learns them instead.

\paragraph{The set transformer as the filter's likelihood.}
A set transformer~\cite{lee2019set} $h_\phi$ predicts these parameters every frame: one token per measurement embeds its features $\xi^m_t$, a learned context token is added and one self-attention layer mixes them all. Thus, each weight depends on the others: when two candidates match the query equally well, neither gets the confidence it would have alone. Measurement tokens output $(\eta^m_t, \sigma^m_t)$ and the context token $(\lambda^0_t, \lambda^h_t)$. Without positional encoding, the likelihood ignores the order of the measurements, and only token features differ across trackers.

\paragraph{Output.}
\label{sec:method:readout}
At every frame the filter outputs the belief, a distribution over position and visibility. For the metrics, we take an online point estimate: the point is visible when its marginal visibility probability, $\sum_p w_{t|t}(p,1)$, exceeds 0.5, and its position is the most probable cell, refined to sub-cell precision with the measurements.

\paragraph{Training end to end.}
\label{sec:method:training}
The set transformer's parameters $\phi$ and the four motion parameters $\theta = (\sigma_K, \varepsilon, \pi^{10}, \pi^{01})$ are trained jointly, end to end through the filter, to minimize the negative log-probability of the true state under the belief,
\begin{equation}
  \cL(\phi, \theta) = -\frac{1}{|\cT|} \sum_{t \in \cT} \log \rho_t,
  \label{eq:loss}
\end{equation}
where $\cT$ are the frames after the query and $\rho_t$ is the belief's mass at the true state, $\rho_t = \sum_p \beta_t(p)\, w_{t|t}(p,1)$ if the point is visible, with $\beta_t$ the bilinear weights of the ground truth on its four surrounding cells, and $\rho_t = \sum_p w_{t|t}(p,0)$ if it is hidden. Each filter step only multiplies by $V \otimes K$ and $\ell_t$ and normalizes, so backpropagation through the whole clip gives the exact gradient without truncation or sampling. Since the loss at a later frame reaches every earlier frame, $h_\phi$ learns to keep weight on a candidate that only later frames confirm. Refer to \supp{sec:supp:details} for the token features, the relation to probabilistic data association, the output and the training details.

\section{Experiments}
\label{sec:experiments}

\subsection{Experimental setup}
\label{sec:exp:setup}

\paragraph{Trackers and training.}
We run BeliefTAP on four frozen trackers, each the state of the art of a different design. Three run online: TAPNext++~\cite{tapnextpp} is recurrent, BootsTAPIR~\cite{doersch2024bootstap} re-detects the point in every frame and Track-On2~\cite{aydemir2025trackon2} keeps a memory. CoTracker3~\cite{karaev2024cotracker3} tracks in windows with a fixed lag of up to seven frames. We call each tracker with BeliefTAP on top Belief-$\langle$tracker$\rangle$, \eg Belief-TAPNext++. BootsTAPIR's cost volume gives the five candidates for all four, since it is online, compares the query with the whole frame and its top five candidates contain the target in 97.6\,\% of the visible frames of AmbiTAP and 76.0 to 97.9\,\% on the existing benchmarks. The target is thus available in most frames, so the oracle is a high ceiling, and a stronger cost volume would only raise it. All four filters share one architecture and training, and only the tracker features in the filter's input token differ. Their grid has $G = 64$ cells per side, 4\,px each at $256\times256$. For each tracker we train two filters: both on AmbiTAP-train, the second together with K-EPIC~\cite{darkhalil2025egopoints}, the semi-synthetic egocentric videos released with EgoPoints, which fill half of every batch.

\paragraph{Model selection.}
We choose the epoch on 10\,\% of the training scenes, held out from training, and every design choice on AmbiTAP-val except the motion model (\cref{sec:exp:analysis}). AmbiTAP-Bench and the existing benchmarks are evaluated once per final model.

\paragraph{Test sets.}
All results on AmbiTAP are on AmbiTAP-Bench, per type and setting (in-distribution, OOD objects, OOD families). On existing benchmarks we evaluate every annotated query of RoboTAP (265 videos, 11,592 queries)~\cite{vecerik2024robotap}, DAVIS (649 queries) and RGB-Stacking (1,496) from TAP-Vid~\cite{doersch2022tapvid}, and the PointOdyssey test set (3,313)~\cite{zheng2023pointodyssey}, all at 256$\times$256 with the query at the first visible frame. No filter is trained on any of them.

\paragraph{Metrics.}
We lead with the metrics of~\cref{sec:amb:metric}: $\delta^{16}$, identity recovery (IR), error reduction (ER) and AJ$_{RD}$ for re-acquisition~\cite{tapnextpp}. For comparison with published trackers, the TAP-Vid metrics~\cite{doersch2022tapvid}, position accuracy $\delta_{avg}$ over thresholds of 1, 2, 4, 8 and 16\,px, occlusion accuracy (OA) and Average Jaccard (AJ) are also reported. All differences are in percentage points (pp) and a change is significant, and colored in the tables, when its paired 95\,\% bootstrap interval over videos or clips excludes zero. Refer to \supp{sec:supp:rule} for these metrics, the coverage of the candidates and the bootstrap intervals.

\begin{table*}[t]
\centering\footnotesize
\setlength{\tabcolsep}{2.4pt}
\resizebox{\linewidth}{!}{\begin{tabular}{@{}ll ccc ccc ccc ccc@{}}
\toprule
 & & \multicolumn{3}{c}{TAPNext++} & \multicolumn{3}{c}{BootsTAPIR} & \multicolumn{3}{c}{Track-On2} & \multicolumn{3}{c}{CoTracker3$^\dagger$} \\
\cmidrule(lr){3-5} \cmidrule(lr){6-8} \cmidrule(lr){9-11} \cmidrule(lr){12-14}
Ambiguity type & Setting & tracker\,/\,oracle & BeliefTAP & IR & tracker\,/\,oracle & BeliefTAP & IR & tracker\,/\,oracle & BeliefTAP & IR & tracker\,/\,oracle & BeliefTAP & IR \\
\midrule
\multirow{3}{*}{\shortstack[l]{Look-alike\\($\delta^{16}$)}} & in-dist. & 96.9\,/\,99.6 & \underline{97.3} (+0.4) & 15 & 72.7\,/\,98.1 & \cellcolor{gain}90.8 (+18.1) & 71 & 69.8\,/\,98.2 & \cellcolor{gain}75.8 (+6.0) & 21 & 88.5\,/\,98.8 & \cellcolor{gain}93.8 (+5.4) & 52 \\
 & OOD obj. & \cellcolor{black!8}98.3\,/\,99.9 & \underline{98.4} (+0.1) & -- & 77.0\,/\,99.7 & \cellcolor{gain}95.0 (+18.0) & 79 & 77.5\,/\,99.6 & \cellcolor{gain}83.0 (+5.5) & 25 & 94.6\,/\,99.9 & \cellcolor{gain}96.0 (+1.4) & 26 \\
 & OOD fam. & 86.1\,/\,99.8 & \cellcolor{gain}\underline{88.3} (+2.2) & 16 & 73.8\,/\,99.8 & \cellcolor{gain}81.5 (+7.7) & 29 & 79.5\,/\,99.9 & 79.4 ($-$0.1) & 0 & 97.9\,/\,100.0 & \cellcolor{loss}96.9 ($-$0.9) & $-$44 \\
\midrule
\multirow{3}{*}{\shortstack[l]{Re-acquisition\\($\delta^{16}$)}} & in-dist. & 76.4\,/\,97.4 & \cellcolor{gain}\underline{81.8} (+5.4) & 26 & 73.2\,/\,94.8 & 71.3 ($-$1.9) & $-$9 & 75.8\,/\,97.4 & \cellcolor{gain}80.8 (+4.9) & 23 & 68.0\,/\,95.2 & \cellcolor{gain}72.7 (+4.7) & 17 \\
 & OOD obj. & \cellcolor{black!8}\underline{96.6}\,/\,98.2 & \cellcolor{loss}93.9 ($-$2.6) & -- & 68.4\,/\,94.3 & \cellcolor{gain}74.3 (+5.9) & 23 & 91.1\,/\,98.3 & 90.9 ($-$0.2) & $-$2 & 76.0\,/\,93.8 & 77.4 (+1.4) & 8 \\
 & OOD fam. & 69.8\,/\,98.2 & \cellcolor{gain}73.1 (+3.3) & 12 & \underline{84.5}\,/\,96.9 & \cellcolor{loss}77.5 ($-$7.1) & $-$57 & 80.8\,/\,98.0 & \cellcolor{gain}82.8 (+2.0) & 12 & 70.4\,/\,96.8 & \cellcolor{gain}75.5 (+5.1) & 19 \\
\midrule
\multirow{3}{*}{\shortstack[l]{Membership\\($\delta^{16}$)}} & in-dist. & 90.1\,/\,99.3 & \cellcolor{gain}\underline{93.6} (+3.5) & 38 & 87.2\,/\,98.7 & \cellcolor{gain}90.7 (+3.5) & 30 & 87.3\,/\,98.7 & \cellcolor{gain}89.2 (+1.8) & 16 & 95.1\,/\,99.4 & 95.2 (+0.1) & 2 \\
 & OOD obj. & 96.2\,/\,99.8 & 97.0 (+0.8) & 22 & 92.2\,/\,99.0 & \cellcolor{gain}95.3 (+3.1) & 46 & 96.8\,/\,99.7 & \underline{97.3} (+0.4) & 15 & \cellcolor{black!8}97.8\,/\,99.6 & 97.6 ($-$0.3) & -- \\
 & OOD fam. & 90.5\,/\,99.1 & \cellcolor{gain}93.4 (+3.0) & 35 & 91.5\,/\,98.9 & \cellcolor{gain}\underline{94.2} (+2.7) & 36 & 89.3\,/\,98.6 & \cellcolor{gain}90.8 (+1.5) & 16 & \cellcolor{black!8}98.9\,/\,99.9 & 98.9 ($-$0.0) & -- \\
\midrule[\heavyrulewidth]
 & mean\,/\,pooled IR & 89.0\,/\,99.0 & \cellcolor{gain}\underline{90.8} (+1.8) & 18 & 80.1\,/\,97.8 & \cellcolor{gain}85.6 (+5.6) & 31 & 83.1\,/\,98.7 & \cellcolor{gain}85.5 (+2.4) & 16 & 87.5\,/\,98.1 & \cellcolor{gain}89.3 (+1.9) & 18 \\
\midrule[\heavyrulewidth]
\multirow{3}{*}{\shortstack[l]{Re-acquisition\\(AJ$_{RD}$)}} & in-dist. & 37.1 & \cellcolor{gain}57.3 (+20.2) &  & \underline{57.8} & \cellcolor{loss}51.6 ($-$6.2) &  & 35.0 & \cellcolor{gain}53.5 (+18.4) &  & 44.8 & \cellcolor{gain}51.2 (+6.4) &  \\
 & OOD obj. & 67.3 & \underline{69.4} (+2.1) &  & 57.7 & 56.9 ($-$0.8) &  & 40.0 & \cellcolor{gain}59.8 (+19.9) &  & 55.3 & \cellcolor{gain}62.4 (+7.1) &  \\
 & OOD fam. & 41.9 & \cellcolor{gain}49.4 (+7.5) &  & \underline{76.8} & \cellcolor{loss}61.5 ($-$15.3) &  & 46.6 & \cellcolor{gain}61.4 (+14.8) &  & 50.6 & \cellcolor{gain}58.0 (+7.5) &  \\
\midrule[\heavyrulewidth]
 & mean & 48.7 & \cellcolor{gain}58.7 (+9.9) &  & \underline{64.1} & \cellcolor{loss}56.6 ($-$7.5) &  & 40.5 & \cellcolor{gain}58.2 (+17.7) &  & 50.2 & \cellcolor{gain}57.2 (+7.0) &  \\
\bottomrule
\end{tabular}}
\caption{\textbf{Identity on AmbiTAP.} $\delta^{16}$ per type and setting on AmbiTAP-Bench and AJ$_{RD}$ on re-acquisition, for each tracker alone\,/\,its oracle and with BeliefTAP trained on AmbiTAP-train (gain in pp), and identity recovery (IR, \%). Averaged over clips, AJ$_{RD}$ over the queries that reappear. Blue\,/\,orange: significant gain\,/\,loss (paired 95\,\% bootstrap). Underlined: best online score in the row. Gray: within 2\,pp of the oracle, so no IR. $^\dagger$Fixed lag of up to seven frames, the others run online.}
\label{tab:suite}
\end{table*}

\subsection{Identity on AmbiTAP}
\label{sec:exp:filter}

\paragraph{State-of-the-art trackers fail under ambiguity.}
Every tracker loses identity on some types of the suite (\cref{tab:suite}). The numbers in the next two paragraphs are on in-distribution clips, the setting the filter is trained for, and the out-of-distribution settings follow in the last paragraph. A low $\delta^{16}$ alone could also mean that the target is not among the candidates, so we compare each tracker with our oracle: the gap between the two is identity the tracker lost although the candidates held the target. The trackers come within 2\,pp of their oracle in only 4 of the 36 cells (gray), and each fails on different types. BootsTAPIR, which re-detects its point in every frame, jumps to the look-alike (72.7, oracle 98.1), Track-On2 also loses look-alikes (69.8), and TAPNext++ and CoTracker3 lose most on re-acquisition (76.4 and 68.0, oracles 97.4 and 95.2). Our filter aims to recover this gap.

\paragraph{The filter recovers identity.}
The filter recovers identity that every tracker loses, with significant $\delta^{16}$ gains in 9 of the 12 in-distribution cells. The gains are largest on look-alikes, whose cue, their appearance and motion over several frames, is exactly what the filter accumulates: it closes 71\,\% of BootsTAPIR's oracle gap. On re-acquisition, the filter finds the target again once it reappears, and the re-detection metric AJ$_{RD}$~\cite{tapnextpp} rises by up to 20\,pp. The exception is BootsTAPIR, whose point and candidates come from the same cost volume, so the filter has no second cue at the reappearance and the random walk delays a re-detection that BootsTAPIR already makes. Membership gains less, since our Kubric scenes of separate objects offer few boundaries between similar surfaces.

\begin{table}[t]
\centering\footnotesize
\setlength{\tabcolsep}{3pt}
\resizebox{\columnwidth}{!}{\begin{tabular}{@{}ll cccc@{}}
\toprule
Dataset & & TAPNext++ & BootsTAPIR & Track-On2 & CoTracker3$^\dagger$ \\
\midrule
\multirow{4}{*}{RoboTAP} & $\delta^{16}$ & \cellcolor{gain}89.8$\to$91.2 & \cellcolor{gain}93.2$\to$94.1 & \cellcolor{gain}96.4$\to$96.6 & \cellcolor{gain}95.0$\to$95.8 \\
 & oracle & 98.9 & 98.2 & 99.3 & 98.9 \\
 & IR\,/\,ER & 15\,/\,14 & 18\,/\,14 & 7\,/\,5 & 22\,/\,17 \\
 & AJ$_{RD}$ & \cellcolor{gain}48.5$\to$49.6 & 40.1$\to$40.3 & \cellcolor{gain}49.0$\to$50.0 & \cellcolor{gain}44.9$\to$46.2 \\
\midrule
\multirow{4}{*}{DAVIS} & $\delta^{16}$ & 98.1$\to$98.0 & 94.6$\to$94.5 & 97.1$\to$97.1 & \cellcolor{loss}96.7$\to$96.1 \\
 & oracle & \cellcolor{black!8}99.1 & 97.9 & \cellcolor{black!8}99.0 & \cellcolor{black!8}98.5 \\
 & IR\,/\,ER & --\,/\,$-$5 & $-$2\,/\,$-$1 & --\,/\,0 & --\,/\,$-$17 \\
 & AJ$_{RD}$ & 54.5$\to$55.9 & 41.2$\to$42.6 & \cellcolor{gain}51.1$\to$53.4 & 51.8$\to$52.0 \\
\midrule
\multirow{4}{*}{RGB-Stacking} & $\delta^{16}$ & 95.7$\to$96.2 & \cellcolor{loss}94.6$\to$94.0 & \cellcolor{loss}98.1$\to$97.4 & 95.7$\to$95.6 \\
 & oracle & 99.4 & 98.6 & \cellcolor{black!8}99.6 & 98.9 \\
 & IR\,/\,ER & 15\,/\,13 & $-$15\,/\,$-$11 & --\,/\,$-$34 & $-$2\,/\,$-$1 \\
 & AJ$_{RD}$ & \cellcolor{gain}48.6$\to$50.5 & \cellcolor{gain}34.5$\to$36.0 & \cellcolor{gain}47.4$\to$52.1 & \cellcolor{gain}38.8$\to$40.5 \\
\midrule
\multirow{4}{*}{PointOdyssey} & $\delta^{16}$ & \cellcolor{gain}67.7$\to$73.9 & 58.3$\to$59.2 & \cellcolor{gain}63.4$\to$64.7 & \cellcolor{gain}62.5$\to$65.6 \\
 & oracle & 86.1 & 78.5 & 84.2 & 81.7 \\
 & IR\,/\,ER & 34\,/\,19 & 4\,/\,2 & 6\,/\,4 & 16\,/\,8 \\
 & AJ$_{RD}$ & \cellcolor{gain}15.6$\to$17.6 & 14.2$\to$13.1 & \cellcolor{gain}16.2$\to$18.0 & 19.1$\to$18.5 \\
\bottomrule
\end{tabular}}
\caption{\textbf{Identity on existing benchmarks.} $\delta^{16}$ and AJ$_{RD}$ of each tracker alone\,$\to$\,with BeliefTAP, the oracle, and IR and ER (\%), on every query. BeliefTAP is trained on AmbiTAP-train and K-EPIC, never on these datasets. Averaging, colors, gray, IR -- and $^\dagger$ as in~\cref{tab:suite}. AJ, $\delta_{avg}$ and OA are in \supp{sec:supp:results}.}
\label{tab:real}
\end{table}

\paragraph{The gains generalize.}
The filter recovers identity on objects and families it never saw in training, not only on the training distribution: it gains significantly in 13 of the 24 out-of-distribution cells. With OOD objects, BootsTAPIR's look-alike gain holds (18.0\,pp, against 18.1\,pp in distribution), and with OOD families every tracker gains on at least one type, TAPNext++ on all three. This suggests that the filter learns how to weigh the evidence rather than the objects or scenes it was trained on. Its three significant $\delta^{16}$ drops are all out of distribution, where the tracker leaves almost no gap to its oracle or where the filter slows BootsTAPIR's re-detection after an occlusion. Among online trackers, BeliefTAP gives the best score in 7 of the 9 type--setting rows. Summed over all cells, the filter closes 16 to 31\,\% of each tracker's gap to its oracle, so every tracker gains overall, whatever its design. Refer to \supp{sec:supp:results} for these drops and the cost where the tracker is already right.

\subsection{Identity on existing benchmarks}
\label{sec:exp:real}

\paragraph{BeliefTAP improves identity accuracy on existing benchmarks.}
Without any training on them, the filter raises $\delta^{16}$ for all four trackers on RoboTAP and for three of the four on PointOdyssey, by up to 6.2\,pp and closing up to 34\,\% of the gap to the oracle (\cref{tab:real}). DAVIS and RGB-Stacking pose little identity ambiguity: the trackers already come within 1 to 4\,pp of their oracle, so little identity is left to recover. Re-detection after occlusion improves as on the suite, with AJ$_{RD}$~\cite{tapnextpp} rising in 14 of the 16 tracker--dataset pairs. AJ, which also scores visibility and positions within 1 to 16\,px, falls by 1.1 to 1.7\,pp on RoboTAP for three of the four trackers, while $\delta_{avg}$ rises for all four, so the drop comes from visibility, whose threshold is fixed at 0.5 and not tuned. These results use the filter trained on AmbiTAP-train and K-EPIC, whose real appearance mainly stops the filter from breaking correct tracks, the frames where the tracker is within 16\,px and the filter is not.

\paragraph{Gains on ambiguous frames.}
Whole-benchmark $\delta^{16}$ averages over every visible frame, whereas ambiguity affects only some frames of some queries, so it dilutes the gains. We label their frames with the automatic labeling of~\cref{sec:amb:rule}, which counts membership as look-alike. Ambiguity is common in existing benchmarks: almost half of RoboTAP's queries and most of PointOdyssey's contain it (\cref{tab:types}). On these frames the filter gains significantly for every tracker and type on RoboTAP and in most cells on PointOdyssey, closing up to 36\,\% of the oracle gap, while queries without ambiguity change little on RoboTAP and, except for BootsTAPIR, gain on PointOdyssey, from drift or from ambiguity our labeling does not detect.

\begin{figure*}[t]
\centering
\IfFileExists{fig/qual_drawio.pdf}{\includegraphics[width=\linewidth]{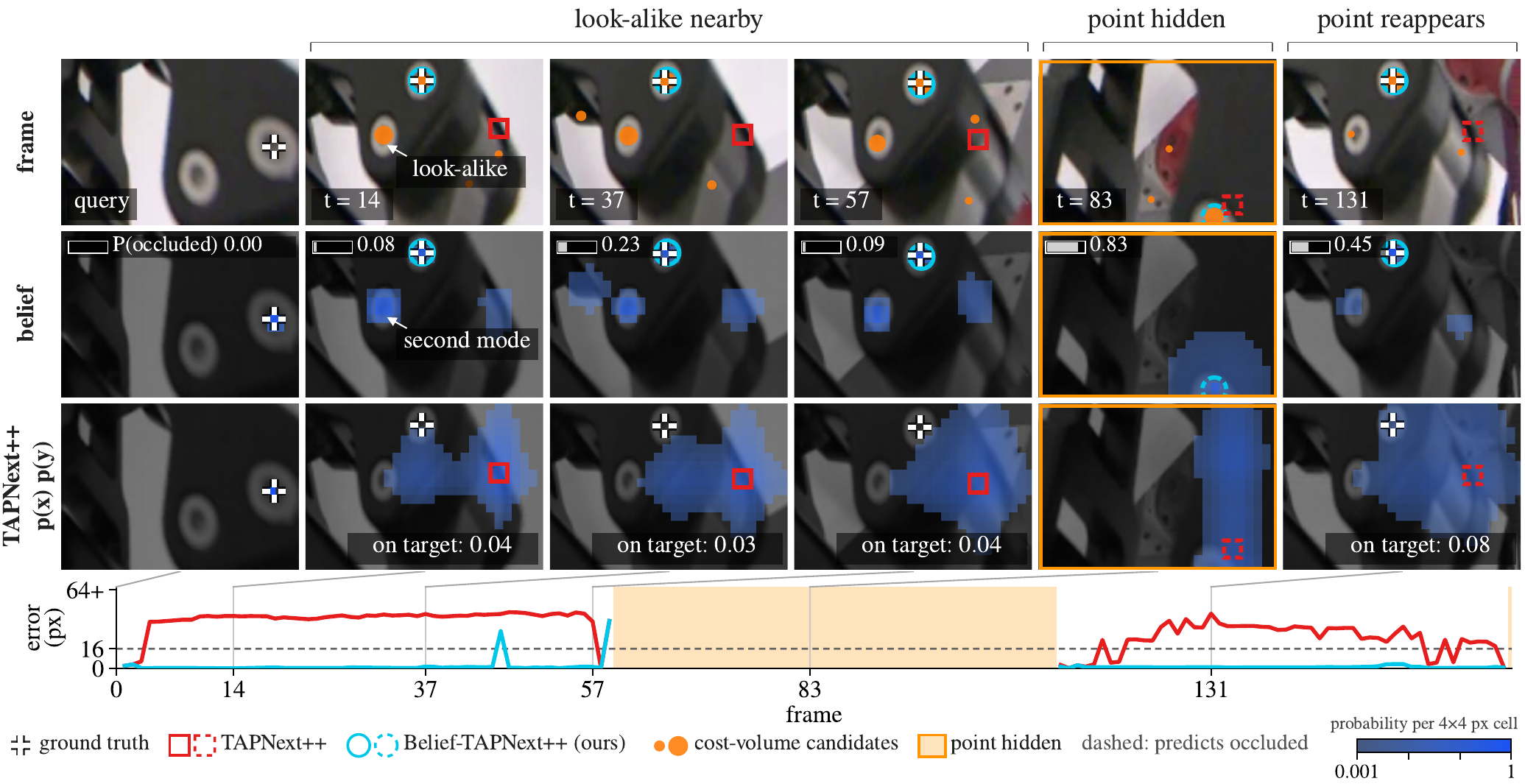}}{\fbox{\parbox{0.95\linewidth}{\centering\vspace{1.5cm}\missing{Real strip (filter + K-EPIC)}\vspace{1.5cm}}}}
\caption{\textbf{What the belief keeps.} A RoboTAP query on a screw hole of a gripper next to a similar hole, with TAPNext++ (red) and Belief-TAPNext++ trained on AmbiTAP-train and K-EPIC (cyan). Rows per key frame: the frame with the ground truth (white cross) and the five candidates (orange, sized by weight), the filter's belief with its occlusion probability as a bar, and TAPNext++'s distribution (the product over $x$ and $y$). TAPNext++ leaves the target within the first frames and is more than 16\,px away on most later frames, with its distribution spread around its wrong point. Belief-TAPNext++ keeps a second mode on the look-alike hole, while its output stays on the target, moves to hidden when the gripper covers the point and returns when it reappears. Bottom: the error of both, with the 16\,px threshold as a dashed line and hidden frames shaded.}
\label{fig:qual}
\end{figure*}

\subsection{Analysis and qualitative results}
\label{sec:exp:analysis}

\paragraph{Uncertainty over which point, not where.}
State-of-the-art trackers output one point per frame, with a visibility and a confidence that score only that point. TAPNext++ is the only one of the four that outputs a distribution, over $x$ and $y$ separately, and it expresses uncertainty about where its point is rather than which point it is (\cref{fig:qual}). Separate distributions over $x$ and $y$ could not hold two candidates anyway, since two modes on each axis combine into four, two of them ghosts where no candidate lies. Our filter instead keeps a weight on every cell of the grid and updates it exactly, without pruning or resampling, so a candidate that later evidence favors can always regain the belief.

\begin{table}[t]
\centering\footnotesize
\setlength{\tabcolsep}{4pt}
\resizebox{\columnwidth}{!}{\begin{tabular}{@{}l ccc ccc@{}}
\toprule
 & \multicolumn{3}{c}{RoboTAP} & \multicolumn{3}{c}{PointOdyssey} \\
\cmidrule(lr){2-4} \cmidrule(lr){5-7}
 & look-alike & re-acq. & none & look-alike & re-acq. & none \\
\midrule
\% queries & 41.5 & 18.9 & 53.3 & 71.7 & 75.7 & 16.7 \\
\midrule
TAPNext++ & 81.7 & 82.1 & 98.2 & 68.4 & 53.9 & 86.4 \\
\quad Belief-TAPNext++ & \cellcolor{gain}84.3 & \cellcolor{gain}83.2 & \cellcolor{gain}98.7 & 69.6 & \cellcolor{gain}61.3 & \cellcolor{gain}99.6 \\
\midrule
BootsTAPIR & 81.6 & 65.8 & 99.9 & 49.2 & 40.3 & 99.4 \\
\quad Belief-BootsTAPIR & \cellcolor{gain}87.1 & \cellcolor{gain}72.1 & \cellcolor{loss}99.8 & \cellcolor{gain}51.4 & \cellcolor{gain}42.2 & \cellcolor{loss}97.4 \\
\midrule
Track-On2 & 92.7 & 85.1 & 99.5 & 60.1 & 51.7 & 88.3 \\
\quad Belief-Track-On2 & \cellcolor{gain}93.0 & \cellcolor{gain}85.9 & \cellcolor{gain}99.6 & \cellcolor{gain}60.4 & \cellcolor{gain}52.6 & \cellcolor{gain}92.9 \\
\midrule
CoTracker3$^\dagger$ & 92.2 & 73.9 & 99.8 & 56.3 & 46.9 & 97.5 \\
\quad Belief-CoTracker3$^\dagger$ & \cellcolor{gain}93.4 & \cellcolor{gain}77.5 & \cellcolor{gain}99.9 & \cellcolor{gain}58.7 & 50.1 & \cellcolor{gain}99.4 \\
\bottomrule
\end{tabular}}
\caption{\textbf{Existing benchmarks per type of ambiguity.} $\delta^{16}$ of each tracker alone and with BeliefTAP (as in~\cref{tab:real}) over the frames of each type found by the labeling of~\cref{sec:amb:rule}, and over the queries without ambiguity (none), pooled over all videos. \% queries: the share of queries containing each type (types can overlap). Colors and $^\dagger$ as in~\cref{tab:suite}. DAVIS and RGB-Stacking are in \supp{sec:supp:results}.}
\label{tab:types}
\end{table}

\paragraph{Effect of the prediction step and the motion model.}
To measure the effect of the prediction step, we train a per-frame re-ranker with the same network, inputs and training but no prediction step. Motion is a key cue for look-alikes, which their motion over time tells apart from the target: on the look-alikes of AmbiTAP-Bench the filter is ahead of the re-ranker in 11 of the 12 tracker--setting cells (3.7\,pp on average), and adding the velocity to the state raises all 12 further, by 3.1\,pp on average. Re-acquisition is different: the motion history is lost while the point is hidden, so only appearance at the reappearance can decide, and the re-ranker matches the filter in most cells while the velocity does not help. The belief over time is thus what recovers look-alikes, whereas re-weighting the candidates of a single frame already recovers most of re-acquisition. On the existing benchmarks the three variants stay within 1\,pp of each other except BootsTAPIR on PointOdyssey, so we keep the smaller random-walk state. Refer to \supp{sec:supp:motion} for these ablations.

\section{Conclusion}
\label{sec:conclusion}

We defined identity ambiguity in TAP as non-unique feature correspondence, with three types: look-alike capture, re-acquisition and membership on the boundary. AmbiTAP, a synthetic suite that isolates each type, shows that four state-of-the-art trackers lose identity, although the candidates hold the target in most frames, because they commit to one candidate per frame. Our tracker-agnostic belief filter, BeliefTAP, instead keeps every plausible candidate with a weight until later frames decide. It closes 16 to 31\,\% of each tracker's gap to the oracle on AmbiTAP, and raises the trackers' identity accuracy by up to 6.2\,pp on existing benchmarks never used for training. The remaining oracle gap shows that the candidates already hold more than the filter recovers, so further cues could resolve more. Its main limitation is that the ambiguity it can resolve is bounded by its candidates, but since the set transformer takes any set of measurements, a stronger candidate proposer or another tracker can raise this bound without changing the method. AmbiTAP isolates each type only in synthetic scenes, so a real-video counterpart with annotated ambiguity types would test identity ambiguity under real appearance and motion. Keeping a belief over candidates instead of committing to one thus lets frozen trackers keep the identity of their points.

\section*{LLM Usage Statement}
\label{sec:llm}
We used Claude (Anthropic), through its Claude Code interface, as an assistant in the research and the writing. \textbf{Code:} under our direction it wrote and debugged some of the research code, including the AmbiTAP generation scripts, the training, evaluation and analysis scripts and the scripts that draw the figures. We specified the methods and experiments and checked the correctness of the code and its outputs. \textbf{Writing:} it edited parts of the text, captions and tables, suggested alternative wordings and checked the reported numbers against our result files. The authors reviewed and revised every sentence. \textbf{Related work:} it helped search the literature and check that the names we introduce do not collide with existing ones. We read and verified every cited work. The research question, the method, the design of AmbiTAP and of the experiments, and all scientific claims are ours, and we take full responsibility for the content of this paper.

{
    \small
    \bibliographystyle{ieeenat_fullname}
    \bibliography{main}
}

\clearpage
\maketitlesupplementary
\appendix
\section{Ambiguity Labeling and Metrics}
\label{sec:supp:rule}

We complete the labeling of~\cref{sec:amb:rule} with what it leaves implicit: how the candidates are extracted, the exact scores $C_\mathrm{gt}$ and $C_\mathrm{far}$ and which frames each event owns. We then show on AmbiTAP-val that the labeling finds the designed ambiguity types and fix its two free choices, the margin $\tau$ and the event end $E$, and we define every metric we report.

\subsection{Labeling Rule}
\label{sec:supp:rule:labeling}

The labeling, like the filter, handles one query at a time. A query is given at its query frame $t_q$, which can differ between the queries of a clip, and for every later frame $t_q < t \le T$ it has a ground-truth position $g_t \in \mathbb{R}^2$ in pixel coordinates of the $256\times256$ frame ($g_t \in [0,256)^2$ when visible), a ground-truth visibility $v_t \in \{0,1\}$ and the position $\hat p_t \in \mathbb{R}^2$ that a method outputs. Scores that pool queries index them by $n$, as in~\cref{sec:amb:metric}, with
\begin{equation}
  \mathcal{V} = \{(n,t) : t > t^n_q,\ v^n_t = 1\}, \quad \mathcal{V}_u = \{(n,t)\in\mathcal{V} : n \in \mathcal{Q}_u\},
\end{equation}
where $\mathcal{Q}_u$ is the set of queries of video $u$.

\paragraph{Candidates and scores.}
BootsTAPIR's cost volume $C_t(x) \in [-1,1]$ is the cosine similarity between the query feature and the feature of frame $t$ at each cell center $x \in [0,256)^2$ of its $32 \times 32$ grid (stride 8\,px). The candidates $z^1_t, \dots, z^M_t \in [0,256)^2$ are its $M = 5$ highest local maxima after non-maximum suppression with a radius of 12\,px, each placed at sub-cell precision by a soft-argmax over its $3\times3$ window, with scores $c^1_t \ge \dots \ge c^M_t$ in $[-1,1]$. On a visible frame, the score of the target and the best score beyond 16\,px, the $C_\mathrm{gt}$ and $C_\mathrm{far}$ of~\cref{sec:amb:rule}, are
\begin{gather}
  C^{\mathrm{gt}}_t = \max\Big(\max_{x:\,\|x-g_t\|\le 16} C_t(x),\ \max_{m:\,\|z^m_t-g_t\|\le 16} c^m_t\Big), \nonumber\\
  C^{\mathrm{far}}_t = \max_{m:\,\|z^m_t-g_t\|> 16} c^m_t ,
\end{gather}
with $C^{\mathrm{far}}_t = -\infty$ when no candidate lies beyond 16\,px. The second term of $C^{\mathrm{gt}}_t$ counts a candidate within 16\,px whose cell center is not. The frame is \emph{ambiguous} when $a_t = 1$, where $a_t \in \{0,1\}$ and the margin is $\tau \ge 0$,
\begin{equation}
  a_t = v_t\, \ind\big[C^{\mathrm{far}}_t \ge C^{\mathrm{gt}}_t - \tau\big], \qquad \tau = 0.05 .
\end{equation}
With $m^{\mathrm{gt}}_t$ the target's candidate, the best one within 16\,px of $g_t$ ($b_t = 0$ if there is none), the frame has a \emph{close look-alike} when another candidate, at least 2\,px from it, also lies within 16\,px of $g_t$ and scores within $\tau$ of $C^{\mathrm{gt}}_t$,
\begin{gather}
  b_t = v_t\, \ind\big[\exists\, m \ne m^{\mathrm{gt}}_t : \|z^m_t - g_t\| \le 16, \nonumber\\
  \|z^m_t - z^{m^{\mathrm{gt}}_t}_t\| \ge 2,\ c^m_t \ge C^{\mathrm{gt}}_t - \tau\big].
\end{gather}

\paragraph{Events.}
A query holds a sequence of events, each with an ambiguity type, a start frame and an end, at most one active at a time. Let $h_t = \max\{0 \le h < t - t_q : v_s = 0 \text{ for all } t-h \le s < t\}$ be the number of hidden frames just before $t$. At a visible frame $t$ with no active event, an event starts if one of three conditions holds, tested in this order, with $a_{T+1} = 0$:
\begin{enumerate}[itemsep=0pt,topsep=2pt]
  \item $h_t \ge 4$ and $\max(a_t, a_{t+1}) = 1$: a re-acquisition.
  \item $b_s = 1$ at a frame $s \le t$ at which no event was active, the target is visible from $s$ to $t$ and $a_t = 1$: a look-alike, the case of membership on the boundary.
  \item $a_t = a_{t+1} = 1$: a look-alike.
\end{enumerate}
An event ends once the target has been visible and unambiguous for $E = 4$ frames in a row, when the target is hidden, or at the end of the track. Event $j$, starting at $t_j$, owns $\mathcal{O}_j = \{t : t_j \le t < t_{j+1},\ v_t = 1\}$, with $t_{j+1} = T + 1$ for the last one. A query with no event is unambiguous.

\paragraph{Why membership is labeled as a look-alike.}
Membership on the boundary differs from a look-alike only in that the look-alike started on a surface that moved with the target, which neither existing annotations nor the cost volume reveal. Once the two surfaces separate, the matching point on the other surface is a look-alike more than 16\,px away, which the rule finds in 94.6\,\% of AmbiTAP-val's membership clips (\cref{tab:supp:validation}). Membership therefore stays a designed ambiguity type of AmbiTAP, where the renderer knows the surfaces, and existing benchmarks are labeled with two ambiguity types: re-acquisition and look-alike.

\subsection{Validation on AmbiTAP}
\label{sec:supp:rule:validation}

We use AmbiTAP-val, on which no result of the paper is reported, for three purposes. Since the ambiguity type of every AmbiTAP clip is known by design (\cref{sec:supp:suite}), it checks that the rule labels the clips of each designed type mostly with events of their own type, it fixes the rule's two free choices, the margin $\tau$ and the event end $E$, and it measures how often the candidates contain the target.

\paragraph{Designed ambiguity types.}
The rule finds a look-alike in 99.6\,\% of the queries of look-alike clips and 94.6\,\% of those of membership clips, and a re-acquisition in 72.4\,\% of those of re-acquisition clips (\cref{tab:supp:validation}). It misses a re-acquisition when neither the reappearance frame nor the next is ambiguous. A query can hold both types, so the rows do not sum to 100\,\%. Results on AmbiTAP are reported per designed ambiguity type and do not depend on the labeling.

\begin{table}[t]
\centering\footnotesize
\resizebox{\columnwidth}{!}{\begin{tabular}{@{}lccc@{}}
\toprule
 & \multicolumn{3}{c}{Labeled} \\
\cmidrule(lr){2-4}
Designed ambiguity type & Look-alike & Re-acquisition & No event \\
\midrule
Look-alike & 99.8 / 98.7 / 100.0 & 22.8 / 7.1 / 39.6 & 0.0 / 0.6 / 0.0 \\
Membership & 91.4 / 99.0 / 99.0 & 11.8 / 1.7 / 3.3 & 0.6 / 1.0 / 0.3 \\
Re-acquisition & 56.9 / 43.3 / 52.9 & 69.2 / 63.3 / 78.8 & 11.7 / 16.7 / 14.4 \\
\bottomrule
\end{tabular}}
\caption{\textbf{The labeling rule on AmbiTAP-val.} Share (\%) of the queries in clips of each designed ambiguity type (rows) with an event of each labeled type (columns), in distribution / OOD objects / OOD families, $\tau = 0.05$, $E = 4$.}
\label{tab:supp:validation}
\end{table}

\paragraph{Margin $\tau$ and event end.}
The margin $\tau$ is a compromise between two errors (\cref{tab:supp:sweep}). A small $\tau$ misses designed look-alikes and a large $\tau$ also labels the controls as look-alikes, whose recolored look-alike keeps some ambiguity. $\tau = 0.05$ is the compromise: it finds 99.6\,\% of the designed look-alikes and leaves 28.9\,\% of the controls without event. The event end $E$ changes every share by less than 1\,pp.

\begin{table}[t]
\centering\footnotesize
\setlength{\tabcolsep}{3pt}
\resizebox{\columnwidth}{!}{\begin{tabular}{@{}lcccc@{}}
\toprule
 & \multicolumn{2}{c}{Look-alike found in} & Re-acq.\ found in & No event in \\
\cmidrule(lr){2-3}\cmidrule(lr){4-4}\cmidrule(lr){5-5}
$\tau$, $E$ & look-alike clips & membership clips & re-acq.\ clips & controls \\
\midrule
0, 4 & 96.9 & 88.0 & 56.3 & 46.5 \\
0.05, 4 (used) & 99.6 & 94.6 & 72.4 & 28.9 \\
0.10, 4 & 99.9 & 94.9 & 83.8 & 18.6 \\
0.05, 2 & 99.6 & 95.3 & 72.4 & 28.9 \\
0.05, 8 & 99.6 & 94.5 & 72.4 & 28.9 \\
\bottomrule
\end{tabular}}
\caption{\textbf{The margin $\tau$ and the event end $E$ on AmbiTAP-val.} Share of the queries of each designed ambiguity type (\%), all settings pooled, the controls of the three types together. The row $\tau = 0.05$, $E = 4$ pools~\cref{tab:supp:validation}.}
\label{tab:supp:sweep}
\end{table}

\paragraph{Coverage of the candidates.}
The labels, the oracle and the filter use the same $M$ candidates. The coverage of the first $M'$ candidates averages $\ind[\min_{m \le M'} \|z^m_t - g_t\| < 16]$ like $\delta^{16}$. On AmbiTAP-val, $M' = 1$, 3, 5 and 8 candidates cover 70.7, 92.9, 97.3 and 98.6\,\% of the visible frames, so more than five adds little. With $M = 5$, the oracle reaches 94.7 to 100\,\% for every designed ambiguity type and setting, so BeliefTAP's errors come mostly from its choice, not from missing candidates. Computed the same way, the $M = 5$ candidates cover 97.6\,\% of the visible frames on AmbiTAP-Bench, 97.4\,\% on RoboTAP, 94.1\,\% on DAVIS, 97.9\,\% on RGB-Stacking and 76.0\,\% on PointOdyssey.

\subsection{Metrics}
\label{sec:supp:metrics}

\paragraph{Identity accuracy and averaging.}
As in TAP-Vid~\cite{doersch2022tapvid}, the $\delta^{16}$ of~\cref{sec:amb:metric} is computed within each video, pooled over its queries, and averaged over videos. The $\delta^{16}$ score of video $u$, $\delta^{16}_u \in [0,100]$, is
\begin{equation}
  \delta^{16}_u = 100\,\frac{|\{(n,t)\in\mathcal{V}_u : \|\hat p^n_t - g^n_t\| < 16\}|}{|\mathcal{V}_u|} .
\end{equation}
$\hat p_t$ is the tracker's point for the tracker alone and BeliefTAP's point estimate otherwise. $\delta_{avg}$, OA and AJ are averaged in the same way. The $\delta^{16}$ of an ambiguity type is the exception: it pools the frames owned by events of that type over all queries of a benchmark, since an event covers only some frames of some videos.

\paragraph{Oracle.}
A visible frame is covered if one of the $M + 1$ measurements, the tracker's point $z^0_t$ or one of the $M$ candidates, lies within 16\,px of the ground truth,
\begin{equation}
  o_t = \ind\Big[\min_{m=0,\dots,M} \|z^m_t - g_t\| < 16\Big],
\end{equation}
and $\delta^{16}_{\mathrm{oracle}}$ averages $o_t$ as $\delta^{16}$ averages the hits. It is the best that any choice among BeliefTAP's measurements can reach.

\paragraph{Identity recovery and error reduction.}
From the video averages of the tracker, BeliefTAP and the oracle,
\begin{equation}
  \mathrm{IR} = 100\,\frac{\delta^{16}_{\mathrm{filter}} - \delta^{16}_{\mathrm{tracker}}}{\delta^{16}_{\mathrm{oracle}} - \delta^{16}_{\mathrm{tracker}}}, \quad
  \mathrm{ER} = 100\,\frac{\delta^{16}_{\mathrm{filter}} - \delta^{16}_{\mathrm{tracker}}}{100 - \delta^{16}_{\mathrm{tracker}}} .
\end{equation}
IR is left undefined (--, gray in~\cref{tab:suite,tab:real}) when $\delta^{16}_{\mathrm{oracle}} - \delta^{16}_{\mathrm{tracker}} \le 2$\,pp, and ER when $\delta^{16}_{\mathrm{tracker}} > 99$, since the ratio is then dominated by noise.

\paragraph{AJ$_{RD}$.}
We also adopt AJ$_{RD}$, introduced by TAPNext++~\cite{tapnextpp}, which measures tracking quality after a point reappears, particularly after it was hidden for a long time. A point reappears at frame $t_r$ when it is visible there after $d \ge 1$ hidden frames, and only eligible reappearances count, those whose $d$ is strictly greater than that of every earlier reappearance of the track. For $d_{\min} \in \{1,4,16,64,256\}$, AJ$_{RD}^{d_{\min}}$ is the Average Jaccard~\cite{doersch2022tapvid} over the frames from each eligible reappearance with $d \ge d_{\min}$ to the end of the track, and AJ$_{RD}$ averages it over the $d_{\min}$ that have such a reappearance. We compute AJ$_{RD}$ per query and average it over the queries that reappear at least once.

\paragraph{Bootstrap intervals.}
BeliefTAP and the tracker are scored on the same queries, so we bootstrap their difference. For a score computed from a set $\mathcal{U}$ of videos, let $\Delta(\mathcal{U})$ be BeliefTAP's score minus the tracker's, computed exactly as in its table. For $b = 1, \dots, B$, with $B = 2{,}000$ ($1{,}000$ for scores per ambiguity type), we draw $\mathcal{U}^*_b$, $|\mathcal{U}|$ videos of $\mathcal{U}$ with replacement, and compute $\Delta(\mathcal{U}^*_b)$. The 95\,\% interval runs from the 2.5\,\% to the 97.5\,\% quantile of $\{\Delta(\mathcal{U}^*_b)\}_{b=1}^{B}$, and a difference is significant, and colored, when its interval excludes zero.

\section{AmbiTAP}
\label{sec:supp:suite}

Our claim is that point trackers lose identity under ambiguity because they keep only the best-matching candidate. Testing it needs videos in which ambiguity is frequent and of a known ambiguity type. Existing benchmarks contain ambiguity, but without type labels and mostly on salient points, which their annotations favor. AmbiTAP provides such videos for three uses: to train BeliefTAP on ambiguity, to stress-test trackers per ambiguity type and to test whether the filter's gains generalize. We describe its ambiguity types and families, its splits, settings and counts, the checks that keep its scenes plausible and what we will release.

\subsection{Ambiguity Types and Families}
\label{sec:supp:suite:families}

\begin{figure}[!p]
\centering
\includegraphics[width=\linewidth]{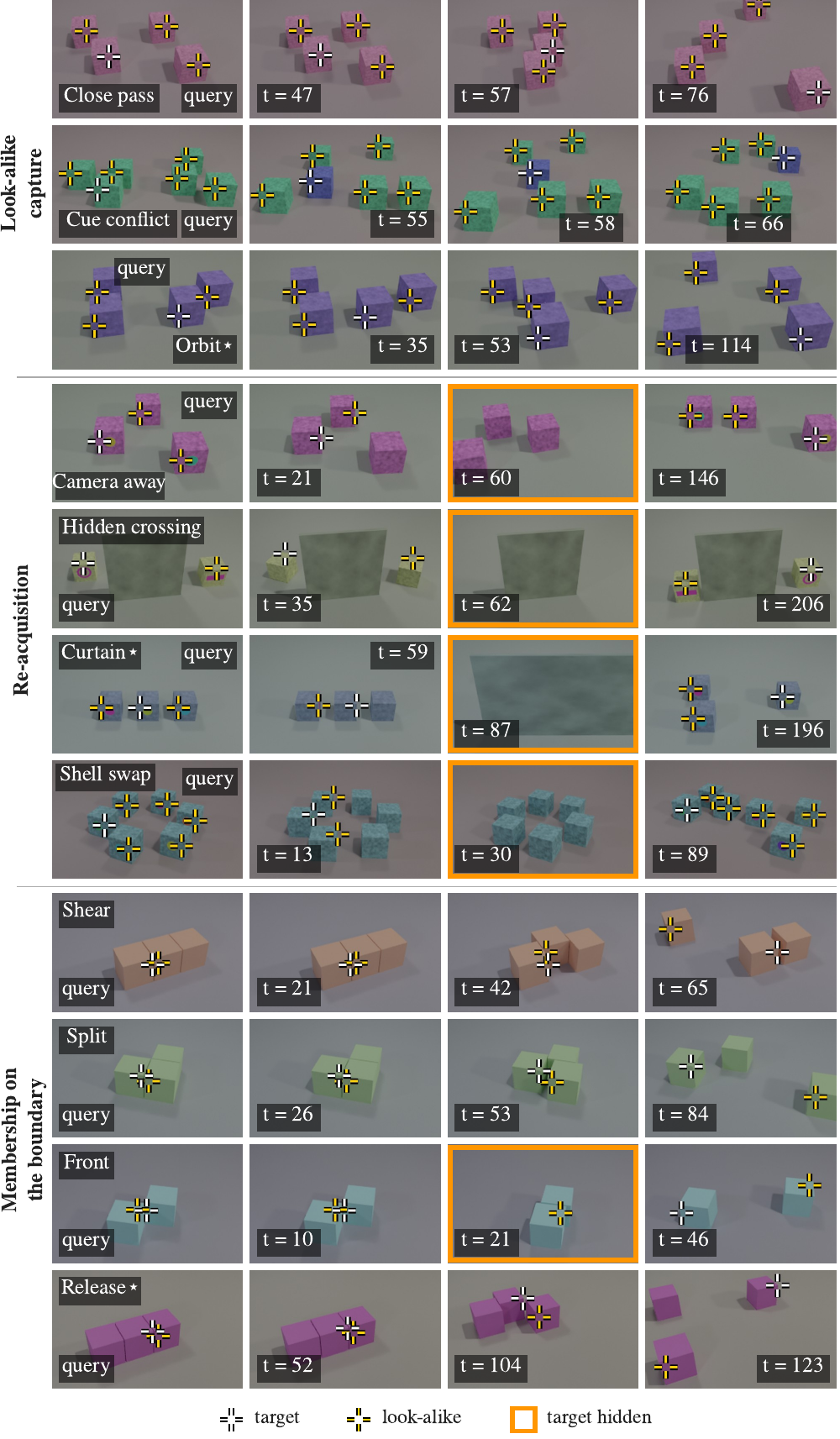}
\caption{\textbf{AmbiTAP families.} One AmbiTAP-Bench clip per family, four key frames each, from the renderer's ground truth. White cross: target. Yellow crosses: its look-alikes, the same local point on every identical object (for membership, the nearest point on the other surface). Amber frame: target hidden. $^\star$: OOD families.
Look-alike capture: \emph{Close pass:} the target passes close to an identical box and only their motion tells them apart. \emph{Cue conflict:} the target changes color while the look-alike keeps the query's color, so appearance alone points to the wrong box. \emph{Orbit:} the target and an identical box circle each other closely, then separate.
Re-acquisition: \emph{Camera away:} the camera pans away while the boxes cross out of view, and their marks face it again only at the end. \emph{Hidden crossing:} boxes whose marks differ in shape, not color, cross behind a wall, then pass or turn back. \emph{Curtain:} a curtain hides two or three boxes while they are shuffled. \emph{Shell swap:} boxes swap places with their marked faces turned away, so the queried points are hidden by the box itself.
Membership on the boundary: Two touching, untextured, identical boxes slide along each other (\emph{shear}), leave in different directions (\emph{split}) or one passes in front of the other (\emph{front}), and only their later motion separates the surfaces. \emph{Release:} two boxes are carried together until one stops.}
\label{fig:supp:families}
\end{figure}

Each ambiguity type of~\cref{sec:ambiguity} is built from families, scene scripts that create its ambiguity in different ways, and each family belongs to one ambiguity type (\cref{fig:supp:families}). Every family is designed so that (a)~the ambiguity is explicit, since the scene contains a look-alike by construction and the main ambiguity type of every clip is known without labeling, (b)~a cue resolves it, such as motion, a mark that becomes visible again or the later motion of the surfaces, and (c)~the cue builds up over several frames after the ambiguity starts, so a single frame does not resolve it.

\begin{figure}[t]
\centering
\includegraphics[width=\linewidth]{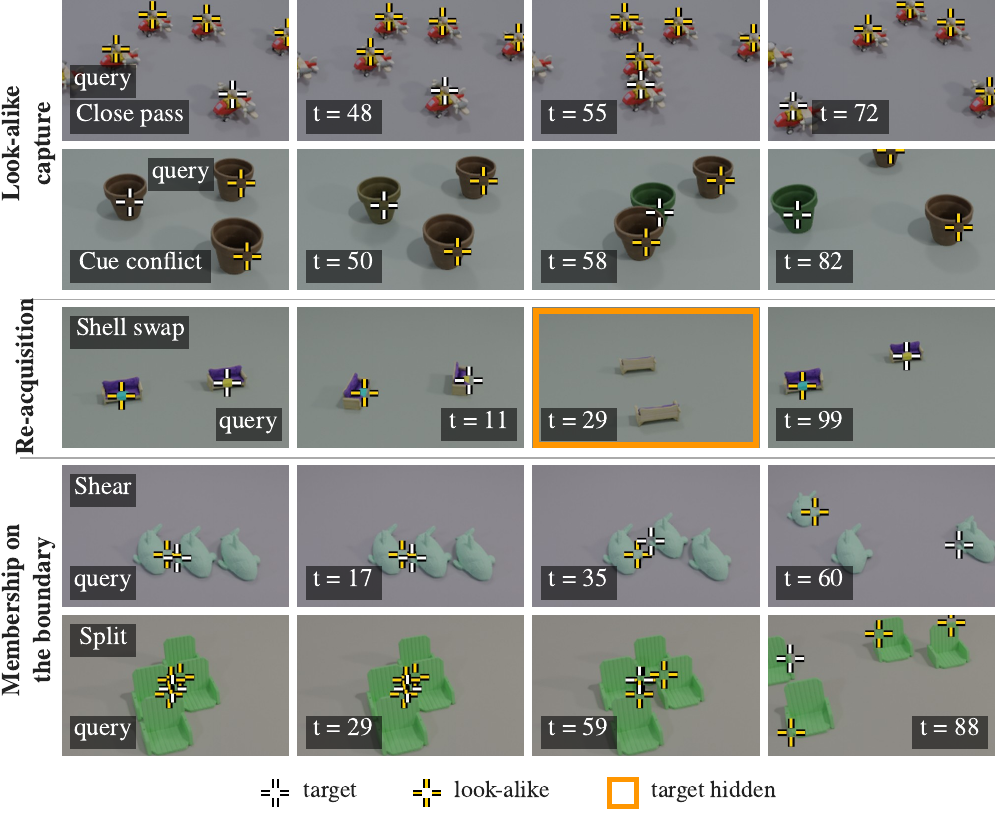}
\caption{\textbf{AmbiTAP families with Google Scanned Objects.} One AmbiTAP-Bench clip in the OOD-objects setting for each of the five families with scanned-object versions, drawn as in~\cref{fig:supp:families}. None of these objects is used in training.}
\label{fig:supp:families_gso}
\end{figure}

\subsection{Splits, Settings and Counts}
\label{sec:supp:suite:counts}

\paragraph{Splits and settings.}
AmbiTAP has three disjoint splits: AmbiTAP-train, AmbiTAP-val and AmbiTAP-Bench, the test split we release as a benchmark. AmbiTAP-val and AmbiTAP-Bench test every ambiguity type in three settings that show whether the gains generalize beyond training: (a)~in distribution, with the training families and objects and new random seeds, (b)~OOD objects, with objects never used in training, which tests whether the filter depends on their appearance, and (c)~OOD families, with families never used in training, which tests whether it learns to keep several hypotheses rather than the script of a family.

\paragraph{Scenes and queries.}
Clips are rendered with Kubric~\cite{greff2022kubric} at $256\times256$ and last 70 to 256 frames (median 112). Timings and positions before the cue that resolves the ambiguity are randomized. Every clip has 12 queries, all visible in the first frame, the query frame.

\paragraph{Objects.}
Boxes are generated per scene (size, color, texture and marks), so no box is repeated in two scenes. Google Scanned Objects~\cite{downs2022gso}, real scanned meshes whose shapes and textures are more varied and harder to match than boxes, widen the training distribution and let us hold out objects (\cref{fig:supp:families_gso}). They come from a training pool in distribution (143 objects in AmbiTAP-train) and, for OOD objects, from objects never used in training: 221 for AmbiTAP-Bench and 22 for AmbiTAP-val.

\paragraph{Control scenes.}
About a quarter of the scenes also have a control version in which the look-alike is recolored or, for scanned objects, replaced by another object, which reduces the ambiguity without removing it (\cref{sec:supp:rule:validation}). They let the filter also learn from scenes in which the tracker's point is mostly right, so that it does not learn to distrust the tracker in every clip, and they are left out of every reported tracking score except the paired comparison of~\cref{sec:supp:motion:ablations} (\cref{tab:supp:controls}).

\paragraph{Plausibility checks.}
We keep the scenes physically plausible, so that the ambiguity arises as in real videos and not from impossible events: objects do not pass through each other, and occluders fully hide what is behind them. Every scene specification is checked before and after rendering.

\begin{table*}[t]
\centering\footnotesize
\setlength{\tabcolsep}{5pt}
\begin{tabular}{@{}llc ccc ccc@{}}
\toprule
 & & & \multicolumn{3}{c}{AmbiTAP-val} & \multicolumn{3}{c}{AmbiTAP-Bench} \\
\cmidrule(lr){4-6}\cmidrule(lr){7-9}
Ambiguity type & Family & Train & ID & OOD obj. & OOD fam. & ID & OOD obj. & OOD fam. \\
\midrule
Look-alike capture & close pass & 302 & 51 & 18 & -- & 130 & 135 & -- \\
 & cue conflict & 295 & 50 & 16 & -- & 116 & 132 & -- \\
 & orbit$^\star$ & -- & -- & -- & 20 & -- & -- & 195 \\
\midrule
Re-acquisition & camera away & 170 & 30 & -- & -- & 91 & -- & -- \\
 & hidden crossing & 65 & 10 & -- & -- & 23 & -- & -- \\
 & shell swap & 150 & 26 & 13 & -- & 50 & 64 & -- \\
 & curtain$^\star$ & -- & -- & -- & 51 & -- & -- & 100 \\
\midrule
Membership on the boundary & shear & 258 & 57 & 24 & -- & 65 & 61 & -- \\
 & split & 135 & 25 & 22 & -- & 33 & 59 & -- \\
 & front & 133 & 24 & -- & -- & 32 & -- & -- \\
 & release$^\star$ & -- & -- & -- & 31 & -- & -- & 129 \\
\midrule
Total & & 1,508 & 273 & 93 & 102 & 540 & 451 & 424 \\
\bottomrule
\end{tabular}
\caption{\textbf{AmbiTAP clips per family, split and setting.} ID: in distribution. $^\star$: OOD families. Every clip has 12 queries. Counts include the control clips (306 in AmbiTAP-train, 106 in AmbiTAP-val and 290 in AmbiTAP-Bench). Train includes the 10\,\% of its scenes used for epoch selection. In distribution, close pass, cue conflict and shell swap include their Google Scanned Objects versions.}
\label{tab:supp:counts}
\end{table*}

\subsection{Release}
\label{sec:supp:suite:release}

As stated in~\cref{sec:benchmark}, we will release AmbiTAP (videos, tracks, visibility, ambiguity type labels and splits), its Kubric generator, our evaluation code and the code and weights of BeliefTAP.

\section{Derivation of BeliefTAP}
\label{sec:supp:details}

Identity ambiguity is resolved by accumulating evidence over frames, so a tracker has to keep every candidate as a weighted hypothesis and update the weights with each frame's evidence. A Bayes filter does exactly this, since it keeps the posterior of the state given every measurement so far. We derive BeliefTAP as such a filter: the smallest state that any tracker can measure, so that a grid holds its posterior exactly, a motion model for what can happen between frames and a likelihood for which measurement, if any, is the point (\cref{sec:supp:details:filter}). We then train it end to end with the exact gradient (\cref{sec:supp:training}) and report what it costs (\cref{sec:supp:details:cost}).

\subsection{Model and Inference}
\label{sec:supp:details:filter}

\paragraph{State-space model.}
Any point tracker measures where the point is and whether it is visible, so the state is the cell and visibility of the point, $x_t = (p_t, v_t) \in \cX = \cP \times \{0,1\}$, with the grid $\cP = \{0, \dots, G-1\}^2$. The measurements of frame $t$ are $\cZ_t = \{(z^m_t, \xi^m_t)\}_{m=0}^{M}$: the tracker's point ($m = 0$) and the $M$ candidates of~\cref{sec:supp:rule}, each with a continuous position $z^m_t \in \mathbb{R}^2$ in grid units, in which the cell centers lie at integer coordinates, and a feature vector $\xi^m_t$, the tracker's confidences or the candidate's cost-volume scores. We assume a Markov state, $p(x_t \mid x_{0:t-1}) = p(x_t \mid x_{t-1})$, and measurements that depend only on the current state, $p(\cZ_t \mid x_{0:t}, \cZ_{1:t-1}) = p(\cZ_t \mid x_t)$. The tracker's point comes from a model with memory, so its errors are correlated over time and this assumption is an approximation. Then, the per-frame trust $\eta^m_t$ of each measurement sets how much it counts in each frame.

\paragraph{Belief.}
Since the state is discrete, the belief is a weighted sum of point masses on the cells,
\begin{equation}
  p(x_t \mid \cZ_{1:t}) = \sum_{x \in \cX} w_{t|t}(x)\, \delta(x_t - x),
\end{equation}
with $w_{t|t}(x) = p(x_t = x \mid \cZ_{1:t})$, so filtering reduces to predicting and updating the weights. At the query frame, all the mass lies on the four visible cells around the query position, with bilinear weights. Both steps, derived below, are exact and differentiable, so the grid holds the posterior of the model and the filter can be trained end to end (\cref{sec:supp:training}).

\paragraph{Prediction.}
The motion model must allow a displacement of a few cells, a reappearance at a distant cell after an occlusion and a change of visibility. By the Markov assumption, the predicted weights are
\begin{equation}
\begin{aligned}
  w_{t|t-1}(p, v) = \sum_{p', v'} & p\big(x_t = (p, v) \mid x_{t-1} = (p', v')\big) \\
  & \times w_{t-1|t-1}(p', v').
\end{aligned}
\end{equation}
We assume (M1) that visibility switches do not depend on position, $p(v_t \mid p_{t-1}, v_{t-1}) = p(v_t \mid v_{t-1})$, and (M2) that a hidden point moves like a visible one, $p(p_t \mid v_t, p_{t-1}, v_{t-1}) = p(p_t \mid p_{t-1})$, so the transition factorizes, $p\big(x_t = (p, v) \mid x_{t-1} = (p', v')\big) = K(p \mid p')\, V_{vv'}$, a position kernel times a visibility transition. The position kernel
\begin{equation}
  K(p \mid p') = (1 - \varepsilon)\, \cN(p; p', \sigma_K^2 \Id) + \frac{\varepsilon}{|\cP|}
\end{equation}
is a random walk for the displacement plus a uniform jump that keeps mass on every cell for a distant reappearance, where $\cN(p; \mu, \sigma^2 \Id)$ is the Gaussian centered at a continuous position $\mu$, evaluated at the cell centers and normalized over $\cP$. The visibility transition $V$ (\cref{eq:predict}) hides a visible point with probability $\pi^{10}$ and reveals a hidden one with probability $\pi^{01}$. Since $K(p \mid p')$ depends only on $p - p'$ except near the border of the grid, where $\cN$ is renormalized, the position step is a convolution, so $w_{t|t-1} = \Pi\, w_{t-1|t-1}$ with $\Pi = V \otimes K$, the belief stacked with the hidden layer first as in the columns of $V$ (\cref{eq:predict}): $K$ blurs each visibility layer and $V$ mixes the two. The parameters $\sigma_K > 0$ and $\varepsilon, \pi^{10}, \pi^{01} \in (0,1)$ are learned and the separable Gaussian makes the convolution two $G \times G$ matrix products per layer.

\paragraph{Update.}
The update corrects the predicted belief with the measurements of frame $t$. We write the measurement probability as $p(\cZ_t \mid x) = \zeta_t\, \ell_t(x)$, with the likelihood $\ell_t : \cX \to \mathbb{R}_{>0}$ and a constant $\zeta_t > 0$ that does not depend on $x$. By Bayes' rule and the measurement assumption, the updated weights are
\begin{equation}
  w_{t|t}(x) = \frac{\zeta_t\, \ell_t(x)\, w_{t|t-1}(x)}{\sum_{x'} \zeta_t\, \ell_t(x')\, w_{t|t-1}(x')} = \frac{\ell_t(x)\, w_{t|t-1}(x)}{\sum_{x'} \ell_t(x')\, w_{t|t-1}(x')},
\end{equation}
so $\zeta_t$ cancels and only $\ell_t$ needs to be modeled.

\paragraph{Likelihood.}
We model the likelihood as a mixture over which measurement, if any, is the point (\cref{eq:lik}),
\begin{equation}
\begin{gathered}
  \ell_t(p,1) = \frac{\lambda^0_t}{|\cP|} + \sum_{m=0}^{M} \eta^m_t\, \cN\big(p; z^m_t, (\sigma^m_t)^2 \Id\big), \\
  \ell_t(p,0) = \frac{\lambda^h_t}{|\cP|},
\end{gathered}
\end{equation}
with $\lambda^0_t, \lambda^h_t, \eta^m_t, \sigma^m_t > 0$. The $m$-th term is measurement $m$ being the point, with trust $\eta^m_t$ and width $\sigma^m_t$, $\lambda^0_t / |\cP|$ is a visible point that no measurement hits and $\lambda^h_t / |\cP|$ is a hidden point, which the measurements do not locate. A set transformer $h_\phi$ predicts these parameters every frame. Each term of $\ell_t$ has a probabilistic meaning, which a classic measurement model makes explicit: the ratio of the two layers,
\begin{equation}
  \frac{\ell_t(p,1)}{\ell_t(p,0)} = \frac{\lambda^0_t}{\lambda^h_t} + \sum_{m=0}^{M} \frac{|\cP|\, \eta^m_t}{\lambda^h_t}\, \cN\big(p; z^m_t, (\sigma^m_t)^2 \Id\big),
\end{equation}
has the form of the likelihood ratio of probabilistic data association (PDA)~\cite{barshalom1975tracking}, the classic single-target tracker in clutter. PDA compares the probability of the measurements if the target is at $p$ with their probability if all of them are clutter,
\begin{equation}
  \frac{p(\cZ_t \mid \text{target at } p)}{p(\cZ_t \mid \text{all clutter})} = (1 - P_D) + \sum_m \frac{P_D}{\lambda_c}\, f(z^m_t \mid p),
\end{equation}
where $P_D \in (0,1]$ is the probability that the target is detected, $\lambda_c > 0$ the spatial density of clutter and $f(\cdot \mid p)$ the density of a measurement produced by a target at $p$. Term by term, $\lambda^0_t / \lambda^h_t$ plays the role of $1 - P_D$, $|\cP|\, \eta^m_t / \lambda^h_t$ that of $P_D / \lambda_c$ and $\cN(\cdot\,; z^m_t, (\sigma^m_t)^2 \Id)$ that of $f$, and our hidden layer takes the role of the all-clutter case. PDA tunes $P_D$, $\lambda_c$ and $f$ by hand and shares them across measurements, whereas $h_\phi$ predicts them for every measurement and frame.

\paragraph{Measurement features.}
The features $\xi^m_t$ of candidate $m \ge 1$ hold three scores: its cosine similarity $c^m_t \in [-1,1]$ to the query (\cref{sec:supp:rule}), its share of the frame, $S^m_t = e^{10 c^m_t} / \sum_x e^{10\, C_t(x)} \in (0,1]$, which is large when it stands out from the rest of the frame, and BootsTAPIR's initial heatmap at the candidate, $H^m_t \in [0,1]$. Those of the tracker's point, $m = 0$, hold seven numbers $\kappa_t \in \mathbb{R}^7$: a visibility logit, positive if and only if the tracker declares the point visible, and up to six of its confidence signals, with scores of the top candidates in the slots a tracker does not fill (\cref{tab:supp:trackerfeat}). A new tracker thus needs only its point and its features.

\begin{table}[t]
\centering\footnotesize
\setlength{\tabcolsep}{2pt}
\resizebox{\columnwidth}{!}{\begin{tabular}{@{}ll>{\raggedright\arraybackslash}p{3.4cm}@{}}
\toprule
Tracker & Visible if & Own confidence signals \\
\midrule
TAPNext++ & $u_t > 0$ & peak and entropy of its $x$ and $y$ position distributions, its mass beyond 12\,px from the mode, feature similarity to the query \\
BootsTAPIR & $(1 - \mathrm{sigm}(u^{\mathrm{occ}}_t))(1 - \mathrm{sigm}(u^{\mathrm{dist}}_t)) > 0.5$ & occlusion and expected-distance logits $u^{\mathrm{occ}}_t$, $u^{\mathrm{dist}}_t$ \\
Track-On2 & $\mathrm{conf}_t \ge 0.8$ & confidence $\mathrm{conf}_t$ \\
CoTracker3 & $\mathrm{vis}_t \cdot \mathrm{conf}_t > 0.6$ & visibility $\mathrm{vis}_t$ and confidence $\mathrm{conf}_t$ \\
\bottomrule
\end{tabular}}
\caption{\textbf{Tracker features.} $u_t$ is TAPNext++'s visibility logit, $\mathrm{sigm}$ the sigmoid, and the other symbols are each tracker's own outputs. The seven features $\kappa_t$ of the tracker's point are the logit of its visibility rule followed by its own signals, with candidate scores filling the remaining slots.}
\label{tab:supp:trackerfeat}
\end{table}

\paragraph{Set transformer $h_\phi$.}
Since the ordering of the set of measurements should not affect the weight that each candidate gets through the likelihood, we use a set transformer~\cite{lee2019set}: its attention weights depend only on the content of the tokens, so reordering the measurements reorders the outputs. It embeds each token with a shared two-layer MLP, $e^m_t = \mathrm{MLP}_\phi(\xi^m_t) \in \mathbb{R}^{96}$. One Transformer encoder layer with four-head self-attention then mixes the $M + 1$ embeddings and a learned context token $e^c$, $(\tilde e^c_t, \tilde e^0_t, \dots, \tilde e^M_t) = \mathrm{TF}_\phi(e^c, e^0_t, \dots, e^M_t)$, masking missing candidates. Finally, a linear head maps each measurement token $\tilde e^m_t$ to $\log \eta^m_t$ and $\tilde\sigma^m_t$, and another the context token $\tilde e^c_t$ to $\log \lambda^0_t$ and $\log \lambda^h_t$, with $\sigma^m_t = \mathrm{softplus}(\tilde\sigma^m_t) + 0.25$. Predicting logarithms keeps the weights $\eta^m_t$, $\lambda^0_t$ and $\lambda^h_t$ positive, so the likelihood stays positive, and the floor of 0.25 keeps any measurement from collapsing onto a single cell. The network has 86,600 parameters.

\paragraph{Output.}
Besides the belief, the filter outputs a visibility and a point. The point is visible if more than half of the belief lies on the visible layer, $\hat v_t = \ind\big[\sum_p w_{t|t}(p,1) > 0.5\big]$, a threshold we did not tune. For the position, we take the most likely cell, $p^*_t = \arg\max_p \sum_v w_{t|t}(p,v)$, and refine it with the measurements near it, $\mathcal{M}_t = \{m : \|z^m_t - p^*_t\|_\infty \le 2 \text{ cells}\}$. If $\mathcal{M}_t$ is not empty, $\hat p_t = z^{m^*}_t$ with
\begin{equation}
  m^* = \arg\max_{m \in \mathcal{M}_t} \eta^m_t \sum_p \cN\big(p; z^m_t, (\sigma^m_t)^2 \Id\big)\, w_{t|t-1}(p,1),
\end{equation}
the measurement whose likelihood term covers the most predicted visible mass. Otherwise $\hat p_t$ is the mean of the belief over the $3 \times 3$ cells around $p^*_t$.

\subsection{Training}
\label{sec:supp:training}

\paragraph{Loss.}
The belief is a distribution over the $2G^2$ discrete states, so we train it as a classifier over the cells, with a soft target that spreads the sub-cell ground truth over its four cells: the loss of~\cref{eq:loss} is the negative log-probability $\rho_t$ that the belief assigns to the true state, averaged over the frames after the query, $L = \sum_t L_t$ with $L_t = -\log \rho_t / |\cT|$. If the point is visible, $\rho_t = \sum_p \beta_t(p)\, w_{t|t}(p,1)$ is the visible layer read at the ground-truth position, interpolated between its four cells with the bilinear weights $\beta_t$, as in the initial belief. If it is hidden, $\rho_t = \sum_p w_{t|t}(p,0)$ is the total hidden mass, since a hidden point's position is not observed. In both cases $\rho_t = \sum_x y_t(x)\, w_{t|t}(x)$ is linear in the belief, with the target $y_t$ equal to $\beta_t$ on the visible layer for a visible point and to one on the hidden layer for a hidden one, so its gradient is $\partial(-\log \rho_t) / \partial w_{t|t}(x) = -y_t(x) / \rho_t$.

\paragraph{Setup.}
The set transformer is first trained alone on single frames, then the whole filter end to end on full queries with Adam (batches of 96 queries, learning rate $10^{-3}$, at most 8 epochs), keeping the epoch with the lowest loss on the held-out AmbiTAP-train clips. The motion parameters are kept valid by a softplus for $\sigma_K$ (plus 0.3) and a sigmoid for $\varepsilon$, $\pi^{10}$ and $\pi^{01}$, and use a $30\times$ larger learning rate. With K-EPIC, half of every batch comes from K-EPIC.

\paragraph{Grid.}
$G = 64$, so a cell spans 4\,px at $256 \times 256$ and the 16\,px threshold of $\delta^{16}$ spans four cells, and the filter uses the $M = 5$ candidates of~\cref{sec:supp:rule}. Neither value was tuned.

\paragraph{Exact gradient over time.}
Since evidence accumulates over frames, the likelihood at a frame must be trained on its effect on the loss at every later frame. One filter step is three operations, $w_{t|t-1} = \Pi\, w_{t-1|t-1}$, $r_t = \ell_t \odot w_{t|t-1}$ and $w_{t|t} = r_t / \nu_t$ with $\nu_t = \one\T r_t$, whose Jacobians are $\Pi$, $\mathrm{diag}(\ell_t)$ and $(I - w_{t|t} \one\T) / \nu_t$. Their product is the Jacobian of a step with respect to the previous belief,
\begin{equation}
  J_t = \frac{\partial w_{t|t}}{\partial w_{t-1|t-1}} = \frac{I - w_{t|t} \one\T}{\nu_t}\, \mathrm{diag}(\ell_t)\, \Pi .
\end{equation}
Since $w_{t|t}$ depends on the parameters both directly and through $w_{t-1|t-1}$, the gradient of the loss at frame $t$ flows back through the products $J_t \cdots J_{j+1}$, so the likelihood at frame $j$ receives credit for the loss at every later frame. We compute this gradient over the whole query, without truncation, by automatic differentiation of the forward pass.

\subsection{Cost}
\label{sec:supp:details:cost}

BeliefTAP adds about 5\,ms per frame online on top of the tracker, almost independently of the number $Q$ of queries tracked together (\cref{tab:supp:cost}). The filter step costs almost the same for 1 and 1,024 queries and needs at most 0.3\,GB of GPU memory. The cost volume needs BootsTAPIR's frame features once per frame for all queries, which peak at 8.4\,GB of GPU memory. With BootsTAPIR as the tracker these features are already computed, and with the other three trackers BootsTAPIR's backbone runs alongside the tracker. Training one filter takes 8 to 11 minutes on AmbiTAP-train and 16 to 21 minutes with K-EPIC on one GPU, from cached outputs of the tracker and the cost volume.

\begin{table*}[t]
\centering\footnotesize
\setlength{\tabcolsep}{5pt}
\begin{tabular}{@{}lcccc@{}}
\toprule
Time per frame\,/\,peak GPU memory & $Q = 1$ & $Q = 64$ & $Q = 256$ & $Q = 1024$ \\
\midrule
TAPNext++ (online, frame by frame) & 9.7\,ms\,/\,1.6\,GB & 9.5\,ms\,/\,1.7\,GB & 9.8\,ms\,/\,1.8\,GB & 12.6\,ms\,/\,2.1\,GB \\
BootsTAPIR (online, frame by frame) & 3.6\,ms\,/\,8.4\,GB & 4.3\,ms\,/\,11.2\,GB & 7.8\,ms\,/\,11.2\,GB & 26.6\,ms\,/\,11.2\,GB \\
Track-On2 (online, frame by frame) & 30.7\,ms\,/\,0.7\,GB & 32.7\,ms\,/\,0.8\,GB & 37.3\,ms\,/\,1.0\,GB & 60.9\,ms\,/\,1.8\,GB \\
CoTracker3 (online, windows of 16 frames, step 8) & 5.3\,ms\,/\,2.4\,GB & 6.3\,ms\,/\,2.4\,GB & 8.5\,ms\,/\,2.4\,GB & 20.8\,ms\,/\,2.5\,GB \\
\midrule
Extracting BootsTAPIR's frame features for the cost volume & 2.08\,ms\,/\,8.4\,GB & 2.08\,ms\,/\,8.4\,GB & 2.08\,ms\,/\,8.4\,GB & 2.08\,ms\,/\,8.4\,GB \\
Extracting the query features and the cost-volume scores & 0.06\,ms & 0.07\,ms & 0.09\,ms & 0.22\,ms \\
Selecting the top $M$ candidates from the scores & 1.09\,ms & 1.10\,ms & 1.10\,ms & 1.10\,ms \\
One BeliefTAP step (likelihood, prediction, update and output) & 1.68\,ms\,/\,12\,MB & 1.74\,ms\,/\,29\,MB & 1.73\,ms\,/\,85\,MB & 1.72\,ms\,/\,309\,MB \\
\midrule
\textbf{Total extra cost of BeliefTAP} & \textbf{4.9\,ms} & \textbf{5.0\,ms} & \textbf{5.0\,ms} & \textbf{5.1\,ms} \\
\bottomrule
\end{tabular}
\caption{\textbf{Runtime and memory} on one RTX PRO 6000 Blackwell GPU, the first 64 frames of a DAVIS video at $256 \times 256$, median of three runs. Online: one frame per call. Each entry is the time per frame and, where it was measured, the peak GPU memory. Every part of BeliefTAP runs online. The extra cost of BeliefTAP sums the cost volume, the candidates and the filter step, which takes the same time on all four trackers.}
\label{tab:supp:cost}
\end{table*}

\providecommand{\sgain}[1]{{\setlength{\fboxsep}{1pt}\colorbox{gain}{#1}}}
\providecommand{\sloss}[1]{{\setlength{\fboxsep}{1pt}\colorbox{loss}{#1}}}
\section{Ablations}
\label{sec:supp:motion}

We remove one part of BeliefTAP at a time and retrain, to show which part recovers identity, and we compare the random walk with a constant-velocity motion model. The belief over time, with several hypotheses, is needed when the evidence accumulates over frames: on AmbiTAP's look-alikes and membership, and most of all without the tracker, where removing the prediction step costs 14 to 21\,pp on look-alikes. On the existing benchmarks, BeliefTAP and its ablations stay within 0.5\,pp $\delta^{16}$ of each other in almost every tracker--dataset pair.

\subsection{Ablations}
\label{sec:supp:motion:ablations}

Each ablation removes one part of BeliefTAP and retrains the filter with the same recipe. They were trained once for each of the four trackers, in both trainings.
\begin{itemize}
\item \emph{No prediction step} (per-frame re-ranker): no evidence is carried over time.
\item \emph{Single hypothesis}: the prediction step is kept, but after every update the belief collapses to a bump at its mode, so only one hypothesis is carried to the next frame.
\item \emph{No tracker as input}: the filter reads only the $M$ cost-volume candidates, so it is the same filter for every tracker.
\end{itemize}

\paragraph{The prediction step and the multiple hypotheses recover look-alikes and membership on AmbiTAP.}
Without the prediction step, look-alike $\delta^{16}$ drops significantly in 10 of the 12 tracker--setting cells, by up to 10.6\,pp, and membership in 7 of 12 (\cref{tab:supp:ablations}). With a single hypothesis, look-alikes drop significantly in 7 of 12 cells, by up to 4.8\,pp, and membership in 4. On re-acquisition neither part helps: both ablations are as good or better in most cells, since the motion history is lost while the point is hidden.

\begin{table*}[t]
\centering\footnotesize
\setlength{\tabcolsep}{3pt}
\resizebox{\linewidth}{!}{\begin{tabular}{@{}llccccccc@{}}
\toprule
 & & \multicolumn{3}{c}{AmbiTAP-Bench} & \multicolumn{4}{c}{Existing benchmarks} \\
\cmidrule(lr){3-5}\cmidrule(lr){6-9}
Tracker & Ablation & Look-alike & Re-acquisition & Membership & RoboTAP & DAVIS & RGB-Stacking & PointOdyssey \\
\midrule
TAPNext++ & no prediction step & \sgain{+0.6}\,/\,+0.2\,/\,\sgain{+2.6} & 0.0\,/\,\sloss{$-$1.5}\,/\,\sloss{$-$1.4} & \sgain{+0.7}\,/\,+0.2\,/\,$-$0.2 & 0.0 & +0.1 & 0.0 & \sgain{+0.5} \\
 & single hypothesis & +0.3\,/\,+0.1\,/\,\sgain{+1.5} & \sloss{$-$1.0}\,/\,\sloss{$-$1.8}\,/\,$-$0.7 & \sgain{+1.1}\,/\,0.0\,/\,$-$0.3 & \sloss{$-$0.1} & 0.0 & +0.1 & 0.0 \\
\midrule
BootsTAPIR & no prediction step & \sgain{+8.2}\,/\,\sgain{+9.3}\,/\,\sgain{+10.6} & \sgain{+2.0}\,/\,\sgain{+9.2}\,/\,$-$1.6 & \sgain{+2.6}\,/\,\sgain{+1.8}\,/\,\sgain{+2.5} & \sloss{$-$0.1} & +0.1 & 0.0 & \sloss{$-$1.4} \\
 & single hypothesis & \sgain{+1.0}\,/\,+0.2\,/\,\sgain{+4.3} & $-$0.2\,/\,$-$0.7\,/\,+0.5 & $-$0.3\,/\,$-$0.2\,/\,\sgain{+0.6} & \sloss{$-$0.4} & $-$0.1 & \sloss{$-$0.3} & $-$0.1 \\
\midrule
Track-On2 & no prediction step & \sgain{+4.3}\,/\,\sgain{+5.3}\,/\,\sgain{+1.9} & $-$0.5\,/\,\sloss{$-$1.3}\,/\,$-$0.4 & \sgain{+1.6}\,/\,\sgain{+0.6}\,/\,\sgain{+1.5} & 0.0 & 0.0 & \sloss{$-$0.5} & $-$0.1 \\
 & single hypothesis & \sgain{+3.4}\,/\,\sgain{+4.8}\,/\,\sgain{+2.2} & $-$0.7\,/\,\sloss{$-$1.3}\,/\,\sloss{$-$1.4} & \sgain{+1.5}\,/\,+0.5\,/\,\sgain{+1.5} & \sloss{$-$0.02} & 0.0 & \sloss{$-$0.5} & $-$0.2 \\
\midrule
CoTracker3$^\dagger$ & no prediction step & \sgain{+1.2}\,/\,\sgain{+1.0}\,/\,$-$0.2 & +0.7\,/\,\sgain{+2.2}\,/\,$-$0.3 & +0.3\,/\,+0.1\,/\,0.0 & \sgain{+0.02} & 0.0 & \sgain{+0.1} & +0.1 \\
 & single hypothesis & +0.4\,/\,\sgain{+0.5}\,/\,+0.1 & $-$1.0\,/\,+0.4\,/\,$-$0.2 & $-$0.2\,/\,+0.1\,/\,0.0 & 0.0 & $-$0.1 & 0.0 & \sloss{$-$0.2} \\
\midrule
No tracker & tracker removed (vs.\ Belief-TAPNext++) & \sgain{+22.6}\,/\,\sgain{+14.2}\,/\,\sgain{+13.0} & \sgain{+16.4}\,/\,\sgain{+25.5}\,/\,\sgain{+5.1} & \sgain{+18.6}\,/\,\sgain{+14.1}\,/\,\sgain{+10.8} & -- & -- & -- & -- \\
 & also no prediction step & \sgain{+14.1}\,/\,\sgain{+21.2}\,/\,\sgain{+13.8} & $-$0.5\,/\,\sgain{+13.2}\,/\,\sloss{$-$4.9} & \sgain{+8.5}\,/\,\sgain{+14.2}\,/\,\sgain{+4.2} & -- & -- & -- & -- \\
 & also single hypothesis & \sgain{+7.1}\,/\,\sgain{+9.0}\,/\,\sgain{+5.6} & \sloss{$-$3.1}\,/\,+0.5\,/\,\sloss{$-$7.9} & \sgain{+2.8}\,/\,+1.8\,/\,\sgain{+1.5} & -- & -- & -- & -- \\
\bottomrule
\end{tabular}}
\caption{\textbf{Ablations.} Each entry is $\Delta\delta^{16} = \delta^{16}(\text{BeliefTAP}) - \delta^{16}(\text{ablated filter})$ in pp, so a positive value means that removing the part loses identity. AmbiTAP-Bench (look-alike, re-acquisition, membership): in distribution\,/\,OOD objects\,/\,OOD families, filters trained on AmbiTAP-train. Existing benchmarks (RoboTAP, DAVIS, RGB-Stacking, PointOdyssey): all queries, filters trained with K-EPIC. Blue\,/\,orange: BeliefTAP is significantly better\,/\,worse than the ablation (paired 95\,\% bootstrap, \cref{sec:supp:metrics}). For the filter without the tracker, the first row compares it with BeliefTAP on TAPNext++, and the next two compare it with its own ablations. $^\dagger$: fixed lag.}
\label{tab:supp:ablations}
\end{table*}

\paragraph{The belief over time recovers AmbiTAP's look-alikes.}
Against the per-frame re-ranker, BeliefTAP is significantly ahead on AmbiTAP look-alikes for every tracker in most settings, by up to 10.6\,pp $\delta^{16}$ (\cref{tab:supp:ablations}). On the existing benchmarks, where ambiguity is common and BeliefTAP gains on its frames (\cref{tab:types}), the re-ranker and BeliefTAP stay within 0.5\,pp $\delta^{16}$ in almost every tracker--dataset pair (\cref{tab:supp:ablations}); AmbiTAP isolates the look-alikes that need evidence accumulated over frames.

\paragraph{BeliefTAP lands on fewer look-alikes.}
On AmbiTAP the renderer gives the track of every look-alike, so we count directly the visible frames on which a point estimate lies within 16\,px of a look-alike rather than of the target, on frames where the two are more than 32\,px apart (\cref{tab:supp:hits}). On look-alike capture in distribution and with OOD objects, BeliefTAP lowers this share significantly for BootsTAPIR, Track-On2 and CoTracker3, from 21.0 to 8.3\,\% for BootsTAPIR in distribution, and it stays below the re-ranker in each of these cells.

\begin{table}[t]
\centering\footnotesize
\setlength{\tabcolsep}{2pt}
\resizebox{\linewidth}{!}{\begin{tabular}{@{}lccc@{}}
\toprule
Tracker & In distribution & OOD objects & OOD families \\
\midrule
TAPNext++ & 2.6\,/\,3.0\,/\,2.4 & 1.6\,/\,1.8\,/\,1.6 & 12.1\,/\,14.2\,/\,11.7 \\
BootsTAPIR & 21.0\,/\,16.4\,/\,\sgain{8.3} & 17.9\,/\,13.9\,/\,\sgain{4.5} & 19.4\,/\,28.9\,/\,18.0 \\
Track-On2 & 29.2\,/\,27.7\,/\,\sgain{23.5} & 22.6\,/\,22.2\,/\,\sgain{17.1} & 20.7\,/\,22.5\,/\,20.3 \\
CoTracker3$^\dagger$ & 10.6\,/\,6.8\,/\,\sgain{5.6} & 5.7\,/\,5.0\,/\,\sgain{4.1} & 2.1\,/\,2.9\,/\,\sloss{3.0} \\
\bottomrule
\end{tabular}}
\caption{\textbf{Look-alike hits.} Share (\%) of the visible frames, among those where the target and a look-alike are visible and more than 32\,px apart, on which the point estimate lies within 16\,px of a look-alike: tracker alone\,/\,per-frame re-ranker\,/\,BeliefTAP, look-alike capture on AmbiTAP-Bench, filters trained on AmbiTAP-train. Lower is better. Blue\,/\,orange: BeliefTAP significantly below\,/\,above the tracker (paired 95\,\% bootstrap over clips). $^\dagger$: fixed lag.}
\label{tab:supp:hits}
\end{table}

\paragraph{Paired controls isolate where the belief helps.}
Each control scene of AmbiTAP-Bench (\cref{sec:supp:suite:counts}) is its original re-rendered with only the look-alike changed (the box recolored, or the scanned object replaced by another), so that appearance tells it from the target much more easily. A clip and its control thus differ mainly in how far appearance resolves the ambiguity. The per-frame re-ranker lacks only the prediction step, so BeliefTAP's gain over it isolates the belief over time. On look-alike capture, this gain is larger on the ambiguous clips than on their controls, by 8 to 10\,pp $\delta^{16}$ for BootsTAPIR and 6 to 7\,pp for Track-On2 (\cref{tab:supp:controls}). On the controls, BeliefTAP and the re-ranker stay within 1.5\,pp in all but one cell, so the gain points to the belief rather than to re-weighting the candidates of each frame. On membership, with new renders in which only the neighboring box is recolored, the gaps are smaller.

\begin{table}[t]
\centering\footnotesize
\setlength{\tabcolsep}{3pt}
\resizebox{\linewidth}{!}{\begin{tabular}{@{}lccccc@{}}
\toprule
 & \multicolumn{3}{c}{Look-alike capture} & \multicolumn{2}{c}{Membership} \\
\cmidrule(lr){2-4}\cmidrule(lr){5-6}
Tracker & ID & OOD obj. & OOD fam. & ID & OOD fam. \\
\midrule
TAPNext++ & $+0.7^*$ & $+0.3$ & $+3.3^*$ & $+0.4$ & $+0.1$ \\
BootsTAPIR & $+9.6^*$ & $+8.2^*$ & $+10.1^*$ & $+3.0^*$ & $+2.3^*$ \\
Track-On2 & $+6.5^*$ & $+6.0^*$ & $+7.3^*$ & $+1.5^*$ & $+1.5^*$ \\
CoTracker3$^\dagger$ & $+0.5$ & $+0.3$ & $-0.2$ & $+0.4$ & $0.0$ \\
\bottomrule
\end{tabular}}
\caption{\textbf{Controls.} BeliefTAP's $\delta^{16}$ gain over the per-frame re-ranker on the ambiguous clips minus the same gain on their controls (pp). Look-alike capture: 1,680 queries in 140 scenes. Membership: 2,400 queries in 200 scenes, re-rendered with only the neighboring box recolored. Filters trained on AmbiTAP-train. ID: in distribution. $^*$: paired 95\,\% bootstrap over scenes excludes zero. $^\dagger$: fixed lag.}
\label{tab:supp:controls}
\end{table}

\subsection{Motion Model}
\label{sec:supp:motion:model}

\paragraph{Velocity in the state.}
We extend the random walk to a switching constant-velocity model. The state also holds the displacement per frame, $x_t = (p_t, v_t, d_t)$ with $d_t \in \{-2, 0, 2\}^2$ cells, so the belief has 9 times more states, and the transition adds a matrix $D$ over the displacements,
\begin{equation}
  p\big(x_t = (p, v, d) \mid x_{t-1} = (p', v', d')\big) = K(p \mid p' + d')\, V_{vv'}\, D_{dd'},
\end{equation}
with $D_{dd'} = 1 - \pi^d$ if $d = d'$ and $\pi^d / 8$ otherwise, where $\pi^d$ is the probability of switching displacement. Each hypothesis thus moves by its displacement and keeps it or switches to another one.

\paragraph{The velocity helps on AmbiTAP look-alikes and membership.}
On AmbiTAP look-alikes the velocity raises all 12 tracker--setting cells over the random walk, all significantly, by 3.1\,pp on average and up to 10.0\,pp (\cref{tab:supp:velocity}), since it also carries the direction of motion, and on membership it is significantly ahead in 9 of 12 cells. On the existing benchmarks the re-ranker, the random walk and the velocity stay within 1\,pp of each other for every tracker and set, except BootsTAPIR on PointOdyssey (\cref{tab:supp:velocity}). The velocity costs the same as the random walk for up to 64 queries but $5.9\times$ as much time and 2.1\,GB of memory at 1,024. This ablation shows that a richer motion model recovers more identity on AmbiTAP, at the same cost for up to 64 queries and with more time and memory for many queries.

\begin{table*}[t]
\centering\footnotesize
\setlength{\tabcolsep}{3pt}
\resizebox{\linewidth}{!}{\begin{tabular}{@{}llcccc@{}}
\toprule
Ambiguity type & Setting & TAPNext++ & BootsTAPIR & Track-On2 & CoTracker3$^\dagger$ \\
\midrule
Look-alike & in-dist. & 96.9\,/\,96.8\,/\,\sgain{97.3}\,/\,\sgain{98.0} & 72.7\,/\,82.6\,/\,\sgain{90.8}\,/\,\sgain{92.9} & 69.8\,/\,71.5\,/\,\sgain{75.8}\,/\,\sgain{83.5} & 88.5\,/\,92.6\,/\,\sgain{93.8}\,/\,\sgain{94.8} \\
 & OOD obj. & 98.3\,/\,98.2\,/\,98.4\,/\,\sgain{98.8} & 77.0\,/\,85.7\,/\,\sgain{95.0}\,/\,\sgain{96.7} & 77.5\,/\,77.7\,/\,\sgain{83.0}\,/\,\sgain{93.0} & 94.6\,/\,95.0\,/\,\sgain{96.0}\,/\,\sgain{97.2} \\
 & OOD fam. & 86.1\,/\,85.7\,/\,\sgain{88.3}\,/\,\sgain{90.3} & 73.8\,/\,70.8\,/\,\sgain{81.5}\,/\,\sgain{86.0} & 79.5\,/\,77.6\,/\,\sgain{79.4}\,/\,\sgain{84.6} & 97.9\,/\,97.1\,/\,96.9\,/\,\sgain{97.8} \\
\midrule
Re-acquisition & in-dist. & 76.4\,/\,81.8\,/\,81.8\,/\,81.4 & 73.2\,/\,69.3\,/\,\sgain{71.3}\,/\,71.2 & 75.8\,/\,81.3\,/\,80.8\,/\,\sloss{79.7} & 68.0\,/\,72.0\,/\,72.7\,/\,\sgain{74.0} \\
 & OOD obj. & 96.6\,/\,95.5\,/\,\sloss{93.9}\,/\,\sgain{95.1} & 68.4\,/\,65.1\,/\,\sgain{74.3}\,/\,74.9 & 91.1\,/\,92.3\,/\,\sloss{90.9}\,/\,90.6 & 76.0\,/\,75.2\,/\,\sgain{77.4}\,/\,77.9 \\
 & OOD fam. & 69.8\,/\,74.5\,/\,\sloss{73.1}\,/\,\sgain{74.1} & 84.5\,/\,79.0\,/\,77.5\,/\,\sloss{76.0} & 80.8\,/\,83.2\,/\,82.8\,/\,\sloss{81.6} & 70.4\,/\,75.8\,/\,75.5\,/\,\sgain{77.9} \\
\midrule
Membership & in-dist. & 90.1\,/\,92.9\,/\,\sgain{93.6}\,/\,\sgain{94.5} & 87.2\,/\,88.0\,/\,\sgain{90.7}\,/\,\sgain{92.2} & 87.3\,/\,87.5\,/\,\sgain{89.2}\,/\,\sgain{91.2} & 95.1\,/\,94.9\,/\,95.2\,/\,95.3 \\
 & OOD obj. & 96.2\,/\,96.7\,/\,97.0\,/\,\sgain{97.5} & 92.2\,/\,93.5\,/\,\sgain{95.3}\,/\,\sgain{96.3} & 96.8\,/\,96.7\,/\,\sgain{97.3}\,/\,\sgain{98.5} & 97.8\,/\,97.4\,/\,97.6\,/\,97.5 \\
 & OOD fam. & 90.5\,/\,93.6\,/\,93.4\,/\,\sgain{94.1} & 91.5\,/\,91.6\,/\,\sgain{94.2}\,/\,\sgain{95.2} & 89.3\,/\,89.3\,/\,\sgain{90.8}\,/\,\sgain{92.7} & 98.9\,/\,98.9\,/\,98.9\,/\,\sloss{98.8} \\
\midrule
Existing benchmarks & RoboTAP & 89.8\,/\,91.2\,/\,91.2\,/\,91.1 & 93.2\,/\,94.2\,/\,\sloss{94.1}\,/\,93.9 & 96.4\,/\,96.6\,/\,96.6\,/\,96.6 & 95.0\,/\,95.8\,/\,\sgain{95.8}\,/\,95.8 \\
 & DAVIS & 98.1\,/\,97.9\,/\,98.0\,/\,98.0 & 94.6\,/\,94.4\,/\,94.5\,/\,94.4 & 97.1\,/\,97.1\,/\,97.1\,/\,97.1 & 96.7\,/\,96.2\,/\,96.1\,/\,96.2 \\
 & RGB-Stacking & 95.7\,/\,96.2\,/\,96.2\,/\,96.2 & 94.6\,/\,94.0\,/\,94.0\,/\,93.9 & 98.1\,/\,97.9\,/\,\sloss{97.4}\,/\,97.0 & 95.7\,/\,95.5\,/\,\sgain{95.6}\,/\,95.5 \\
 & PointOdyssey & 67.7\,/\,73.5\,/\,\sgain{73.9}\,/\,73.9 & 58.3\,/\,60.7\,/\,\sloss{59.2}\,/\,57.7 & 63.4\,/\,64.8\,/\,64.7\,/\,64.7 & 62.5\,/\,65.5\,/\,65.6\,/\,65.4 \\
\bottomrule
\end{tabular}}
\caption{\textbf{Belief over time and motion model.} $\delta^{16}$ per cell: tracker alone\,/\,per-frame re-ranker\,/\,BeliefTAP (random walk)\,/\,velocity in the state. AmbiTAP-Bench: filters trained on AmbiTAP-train. Existing benchmarks: all queries, filters trained with K-EPIC. Blue\,/\,orange: significant gain\,/\,loss (paired 95\,\% bootstrap, \cref{sec:supp:metrics}) of the random walk over the re-ranker on the third value and, on AmbiTAP-Bench, of the velocity over the random walk on the fourth.}
\label{tab:supp:velocity}
\end{table*}

\renewcommand{\dbltopfraction}{0.95}\setcounter{dbltopnumber}{4}
\section{Accuracy on Standard Metrics}
\label{sec:supp:results}

We check that BeliefTAP keeps the tracker's accuracy on the standard metrics and on the frames without ambiguity.

\paragraph{Standard TAP-Vid metrics.}
BeliefTAP changes $\delta_{avg}$ by $-$0.2 to +5.2\,pp and raises it significantly on RoboTAP for all four trackers, with no significant drop anywhere (\cref{tab:supp:standard}). Where the tracker is already right, BeliefTAP costs little: on the queries without ambiguity it changes $\delta^{16}$ by at most 0.5\,pp on RoboTAP and DAVIS and loses at most 2.0\,pp elsewhere (\cref{tab:types,tab:supp:types}). AJ falls on RoboTAP by 1.0 to 1.6\,pp for three of the four trackers (\cref{sec:exp:real}), and the drop comes from visibility, not from the positions: BeliefTAP predicts more frames as visible than the tracker, and AJ with BeliefTAP's positions and the tracker's visibility is within 0.5\,pp of the tracker or higher in all 16 tracker--dataset pairs.

\begin{table*}[t]
\centering\footnotesize
\setlength{\tabcolsep}{4pt}
\begin{tabular}{@{}lcccc@{}}
\toprule
 & RoboTAP & DAVIS & RGB-Stacking & PointOdyssey \\
Method & AJ\,/\,$\delta_{avg}$\,/\,OA & AJ\,/\,$\delta_{avg}$\,/\,OA & AJ\,/\,$\delta_{avg}$\,/\,OA & AJ\,/\,$\delta_{avg}$\,/\,OA \\
\midrule
TAPNext++ & 60.8\,/\,74.8\,/\,89.8 & 66.3\,/\,79.5\,/\,92.2 & 73.4\,/\,84.8\,/\,95.2 & 22.6\,/\,41.2\,/\,71.8 \\
Belief-TAPNext++ & \sgain{61.1}\,/\,\sgain{76.1}\,/\,\sloss{89.2} & 65.9\,/\,79.5\,/\,92.1 & 74.0\,/\,\sgain{85.8}\,/\,\sloss{94.9} & 22.7\,/\,\sgain{46.4}\,/\,69.9 \\
\midrule
BootsTAPIR & 62.0\,/\,74.2\,/\,88.5 & 59.7\,/\,72.2\,/\,87.0 & 69.4\,/\,81.1\,/\,88.8 & 18.8\,/\,36.5\,/\,68.4 \\
Belief-BootsTAPIR & \sloss{60.6}\,/\,\sgain{74.8}\,/\,\sgain{89.4} & \sloss{57.6}\,/\,72.3\,/\,88.5 & \sloss{67.1}\,/\,80.9\,/\,\sgain{91.4} & \sloss{17.0}\,/\,37.1\,/\,68.0 \\
\midrule
Track-On2 & 67.0\,/\,80.0\,/\,92.7 & 64.9\,/\,78.6\,/\,90.2 & 69.6\,/\,84.4\,/\,87.3 & 24.0\,/\,42.9\,/\,71.4 \\
Belief-Track-On2 & \sloss{66.0}\,/\,\sgain{80.1}\,/\,\sloss{91.9} & \sloss{63.9}\,/\,78.6\,/\,90.0 & \sgain{72.3}\,/\,84.3\,/\,\sgain{94.4} & 23.8\,/\,\sgain{43.8}\,/\,70.8 \\
\midrule
CoTracker3$^\dagger$ & 65.9\,/\,78.8\,/\,90.5 & 64.6\,/\,77.0\,/\,90.4 & 71.2\,/\,83.5\,/\,91.0 & 24.2\,/\,41.1\,/\,70.1 \\
Belief-CoTracker3$^\dagger$ & \sloss{64.3}\,/\,\sgain{79.4}\,/\,90.1 & \sloss{63.8}\,/\,76.8\,/\,91.3 & \sloss{69.7}\,/\,83.6\,/\,\sgain{91.7} & \sloss{22.1}\,/\,\sgain{42.9}\,/\,69.3 \\
\bottomrule
\end{tabular}
\caption{\textbf{Standard TAP-Vid metrics.} AJ\,/\,$\delta_{avg}$\,/\,OA~\cite{doersch2022tapvid} of the trackers alone and with BeliefTAP trained on AmbiTAP-train and K-EPIC. Blue\,/\,orange: significant gain\,/\,loss of BeliefTAP over the tracker (paired 95\,\% bootstrap).}
\label{tab:supp:standard}
\end{table*}

\paragraph{DAVIS and RGB-Stacking per ambiguity type.}
On the two benchmarks where the trackers leave little gap to their oracle, no ambiguity type gains significantly, and 4 of the 16 cells lose 0.8 to 2.1\,pp (\cref{tab:supp:types}). On the queries without ambiguity BeliefTAP stays within 0.1\,pp of the tracker on DAVIS, and BootsTAPIR and Track-On2 lose 0.8\,pp on RGB-Stacking.

\begin{table*}[t]
\centering\footnotesize
\setlength{\tabcolsep}{4pt}
\begin{tabular}{@{}llccccc@{}}
\toprule
Set & Ambiguity type & \% queries & TAPNext++ & BootsTAPIR & Track-On2 & CoTracker3$^\dagger$ \\
\midrule
DAVIS & Look-alike & 54.7 & 96.5\,$\to$\,96.4 & 89.9\,$\to$\,89.8 & 92.8\,$\to$\,92.9 & 94.9\,$\to$\,\sloss{93.1} \\
 & Re-acquisition & 17.6 & 90.8\,$\to$\,89.7 & 63.6\,$\to$\,63.3 & 84.2\,$\to$\,83.7 & 75.6\,$\to$\,76.3 \\
 & None & 37.1 & 99.9\,$\to$\,100.0 & 99.9\,$\to$\,99.9 & 100.0\,$\to$\,99.9 & 100.0\,$\to$\,100.0 \\
\midrule
RGB-Stacking & Look-alike & 37.4 & 83.6\,$\to$\,85.4 & 78.2\,$\to$\,78.3 & 94.1\,$\to$\,\sloss{93.3} & 83.7\,$\to$\,83.2 \\
 & Re-acquisition & 19.8 & 79.3\,$\to$\,78.8 & 68.0\,$\to$\,\sloss{65.9} & 84.7\,$\to$\,\sloss{83.6} & 70.7\,$\to$\,71.3 \\
 & None & 57.6 & 99.5\,$\to$\,\sgain{99.8} & 99.8\,$\to$\,\sloss{99.0} & 100.0\,$\to$\,\sloss{99.2} & 100.0\,$\to$\,99.9 \\
\bottomrule
\end{tabular}
\caption{\textbf{DAVIS and RGB-Stacking per ambiguity type}, as~\cref{tab:types}: $\delta^{16}$ of the tracker alone\,$\to$\,with BeliefTAP over the frames each type owns, pooled over all videos. Blue\,/\,orange: significant gain\,/\,loss of BeliefTAP over the tracker (paired 95\,\% bootstrap, \cref{sec:supp:metrics}).}
\label{tab:supp:types}
\end{table*}

\paragraph{Oracle per ambiguity type.}
\Cref{tab:supp:oracle_types} gives the oracle and the identity recovery on the frames of each ambiguity type of~\cref{tab:types}. BeliefTAP closes up to 36\,\% of the oracle gap on these frames, for BootsTAPIR on RoboTAP's look-alike frames.

\begin{table*}[t]
\centering\footnotesize
\setlength{\tabcolsep}{6pt}
{\begin{tabular}{@{}lcccc@{}}
\toprule
 & \multicolumn{2}{c}{RoboTAP} & \multicolumn{2}{c}{PointOdyssey} \\
\cmidrule(lr){2-3}\cmidrule(lr){4-5}
Tracker & Look-alike & Re-acq. & Look-alike & Re-acq. \\
\midrule
TAPNext++ & 98.2\,/\,16 & 94.5\,/\,9 & 84.1\,/\,8 & 77.9\,/\,31 \\
BootsTAPIR & 96.7\,/\,36 & 89.7\,/\,26 & 74.3\,/\,9 & 66.8\,/\,7 \\
Track-On2 & 98.8\,/\,5 & 95.6\,/\,8 & 81.8\,/\,2 & 75.7\,/\,3 \\
CoTracker3$^\dagger$ & 98.6\,/\,19 & 91.8\,/\,20 & 78.8\,/\,11 & 71.4\,/\,13 \\
\bottomrule
\end{tabular}}
\caption{\textbf{Oracle and identity recovery per ambiguity type.} $\delta^{16}$ of the oracle\,/\,IR (\%) of BeliefTAP trained with K-EPIC, over the frames each type owns, pooled over all videos, as in~\cref{tab:types}. $^\dagger$: fixed lag.}
\label{tab:supp:oracle_types}
\end{table*}

\paragraph{Drops on AmbiTAP.}
The three significant $\delta^{16}$ drops of~\cref{tab:suite} are all out of distribution. The largest is BootsTAPIR on re-acquisition with OOD families ($-$7.1\,pp). BootsTAPIR re-detects the point as soon as it reappears, but its point and the candidates come from the same cost volume, so BeliefTAP gets no second cue, and its belief, which stays near where the point was hidden, takes a few frames to follow. The other two, TAPNext++ on re-acquisition with OOD objects ($-$2.6\,pp) and CoTracker3 on look-alikes with OOD families ($-$0.9\,pp), are cells where the tracker is already close to its oracle.

\section{Qualitative Results per Ambiguity Type}
\label{sec:supp:qual}

We compare qualitatively TAPNext++ alone with three filters on top of it, the per-frame re-ranker, BeliefTAP with the random walk and BeliefTAP with the constant-velocity model, on each ambiguity type of AmbiTAP and on look-alikes of existing benchmarks.

\begin{figure*}[t]
\centering
\includegraphics[width=\linewidth]{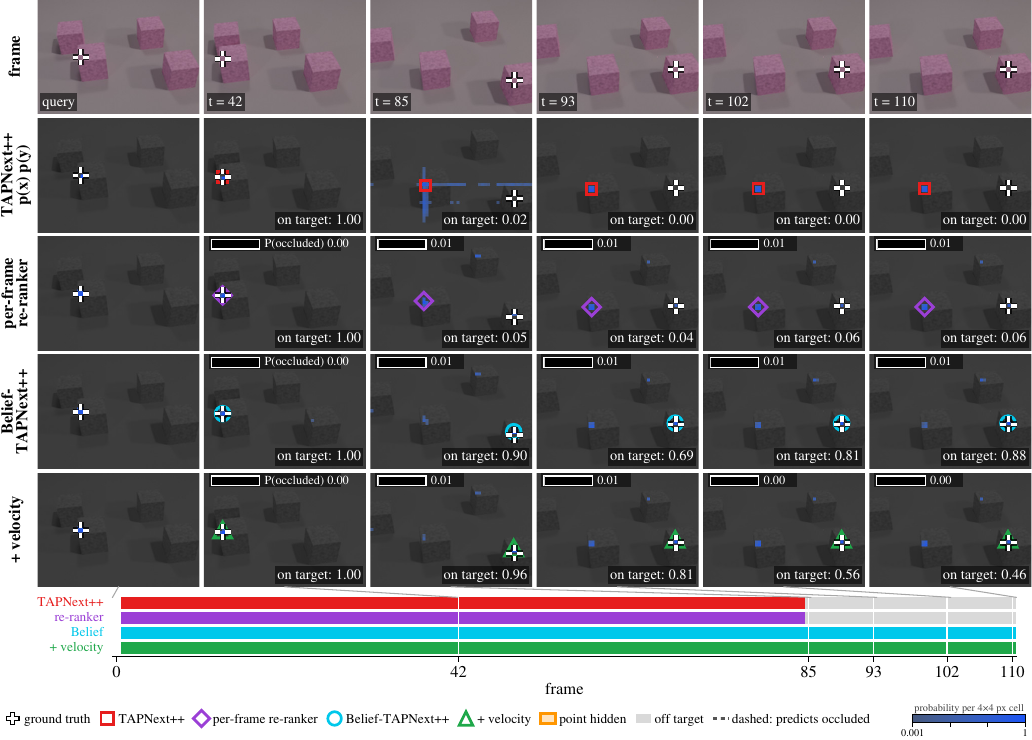}
\caption{\textbf{Close pass (look-alike)} on AmbiTAP-Bench, filters trained on AmbiTAP-train, drawn as~\cref{fig:qual}. Columns: the query and five key frames. Rows: the frame with the ground truth (white cross); TAPNext++'s distribution $p(x)\,p(y)$ and its point (red square); the per-frame re-ranker's posterior (purple diamond); the belief of Belief-TAPNext++ (cyan ring); the belief with velocity in the state, summed over velocities (green triangle). Heat: probability per $4 \times 4$\,px cell, log scale. Bar: $P(\text{occluded})$. Dashed marker: predicted occluded. On target, in each panel: the probability mass within 16\,px of the ground truth. Amber frame: target hidden. Bottom: per frame, each method's point within 16\,px of the ground truth (its colour), farther (gray), or the target hidden (light amber).}
\label{fig:supp:qual_close}
\end{figure*}

\begin{figure*}[t]
\centering
\includegraphics[width=\linewidth]{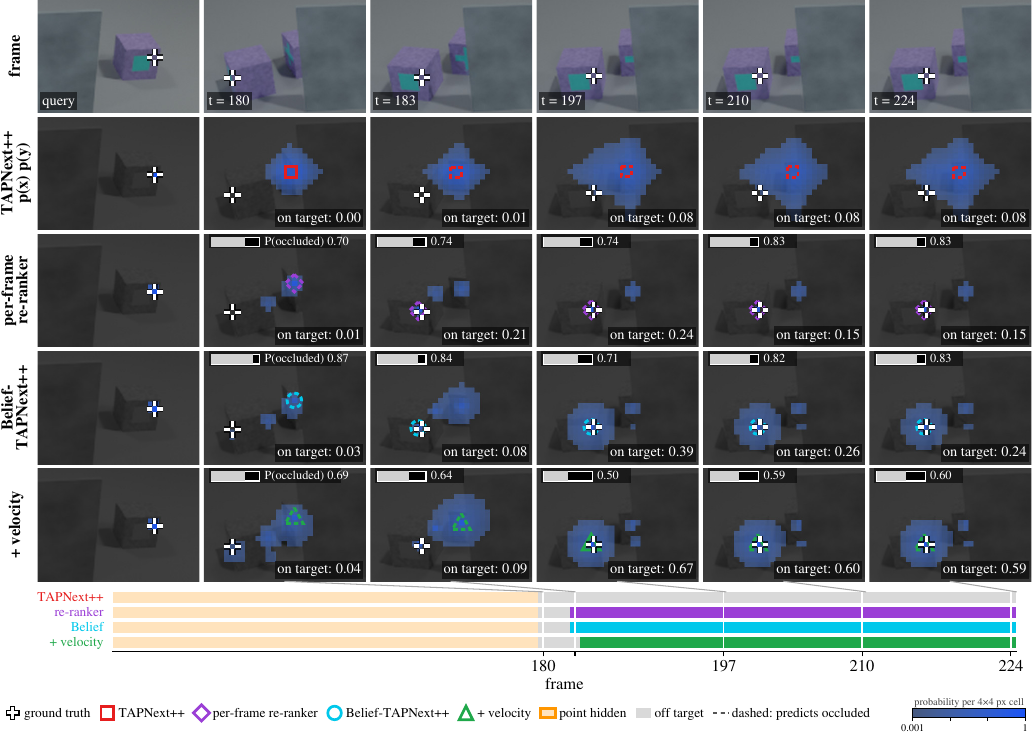}
\caption{\textbf{Hidden crossing (re-acquisition)} on AmbiTAP-Bench, as in~\cref{fig:supp:qual_close}.}
\label{fig:supp:qual_crossing}
\end{figure*}

\begin{figure*}[t]
\centering
\includegraphics[width=\linewidth]{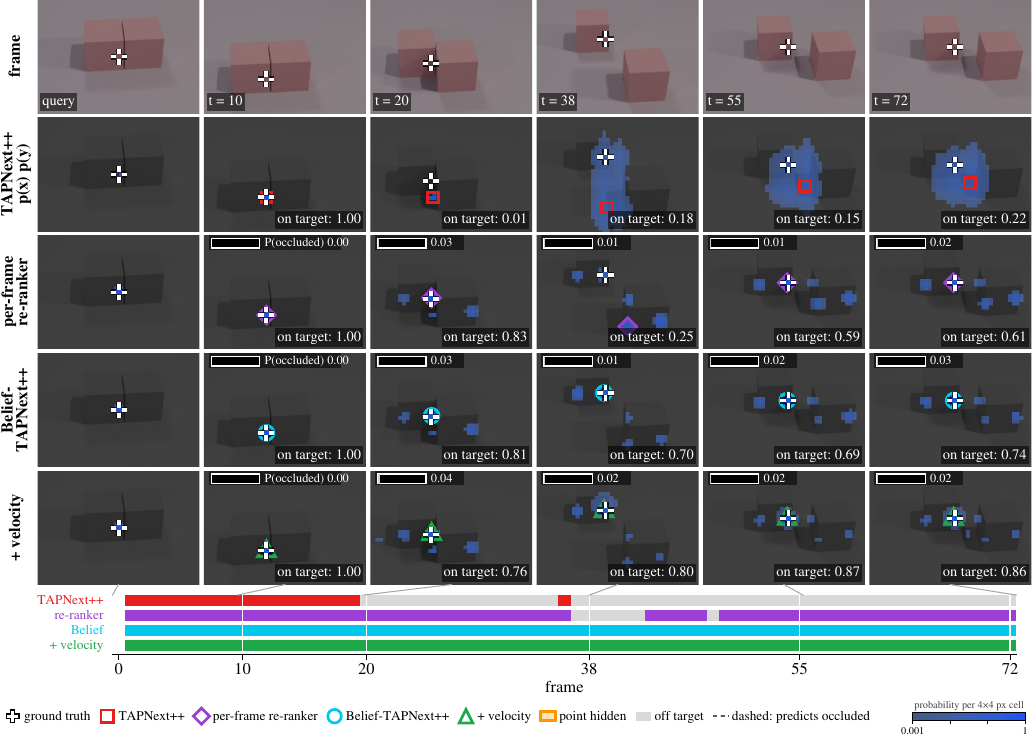}
\caption{\textbf{Shear (membership)} on AmbiTAP-Bench, as in~\cref{fig:supp:qual_close}.}
\label{fig:supp:qual_shear}
\end{figure*}

\paragraph{AmbiTAP.}
\Cref{fig:supp:qual_close,fig:supp:qual_crossing,fig:supp:qual_shear} show one AmbiTAP-Bench query per ambiguity type with TAPNext++, from the families of~\cref{fig:suite}: close pass, hidden crossing and shear. In each query TAPNext++ loses the target: on target in 76, 42 and 28\,\% of the visible frames, against 100, 96 and 100\,\% for Belief-TAPNext++. The per-frame re-ranker stays on the target as well in the hidden crossing (96\,\%) but loses the close pass (76\,\%), where only motion tells the boxes apart.

\begin{figure*}[t]
\centering
\includegraphics[width=\linewidth]{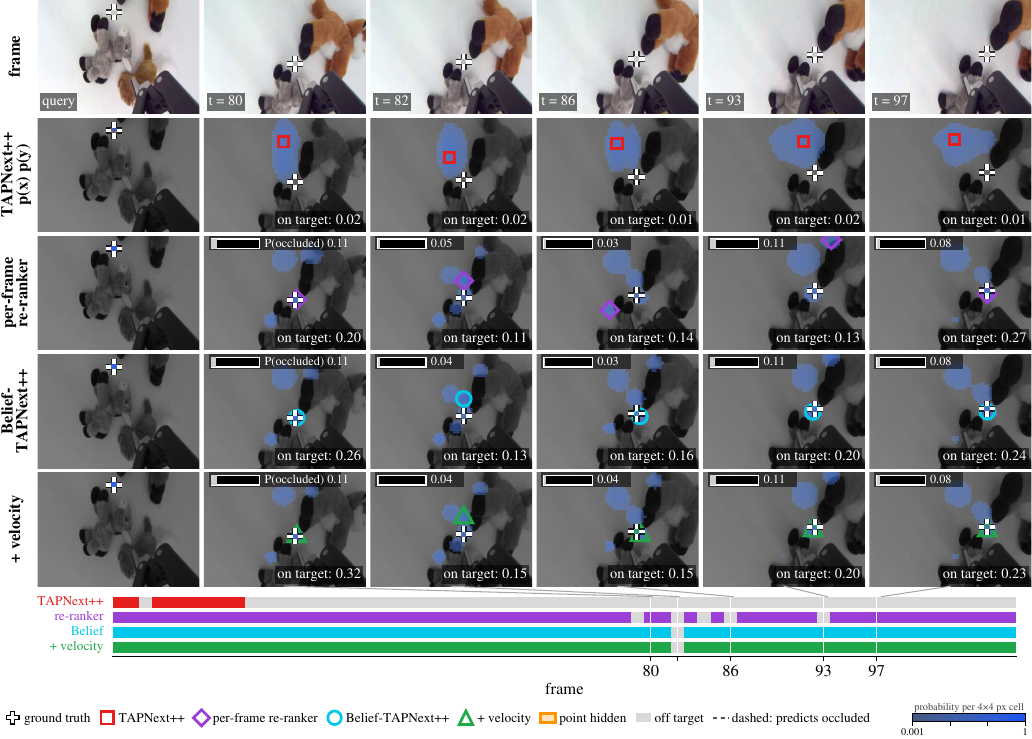}
\caption{\textbf{RoboTAP look-alike event 1}, TAPNext++ with filters trained on AmbiTAP-train and K-EPIC, drawn as~\cref{fig:supp:qual_close}. Columns: the query and five frames of the event.}
\label{fig:supp:qual_robotap0}
\end{figure*}

\begin{figure*}[t]
\centering
\includegraphics[width=\linewidth]{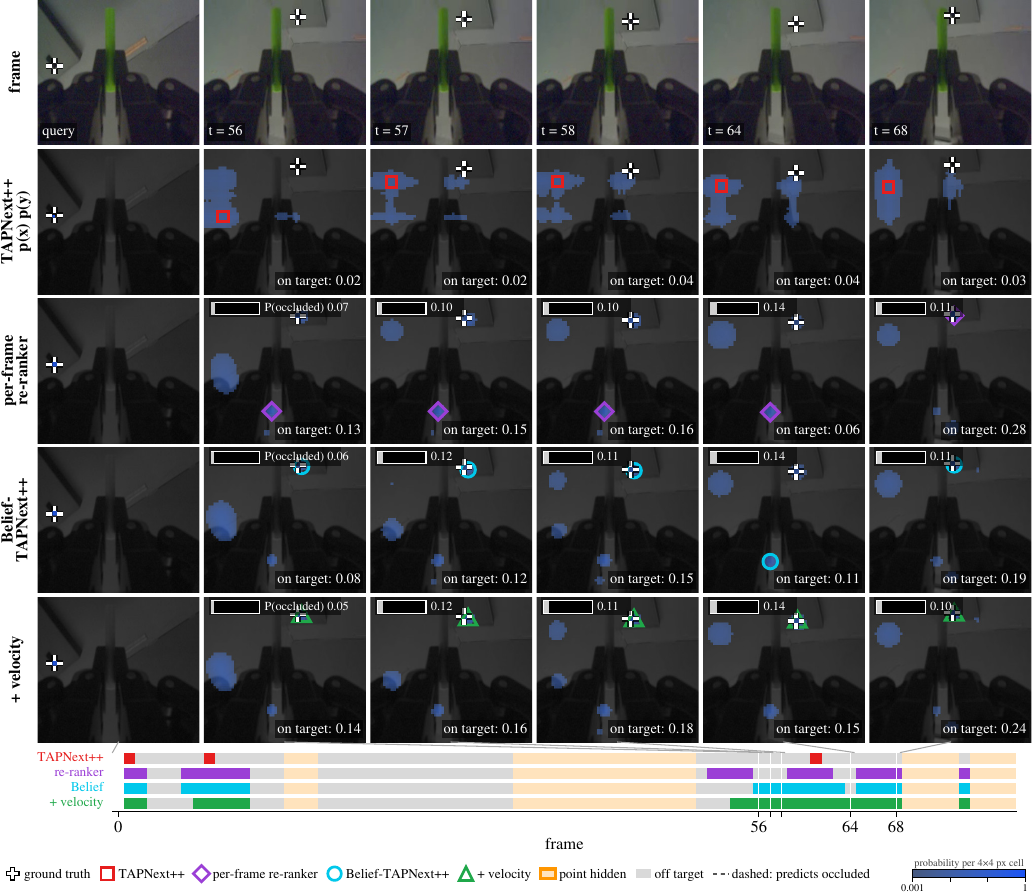}
\caption{\textbf{RoboTAP look-alike event 2}, as in~\cref{fig:supp:qual_robotap0}.}
\label{fig:supp:qual_robotap1}
\end{figure*}

\begin{figure*}[t]
\centering
\includegraphics[width=\linewidth]{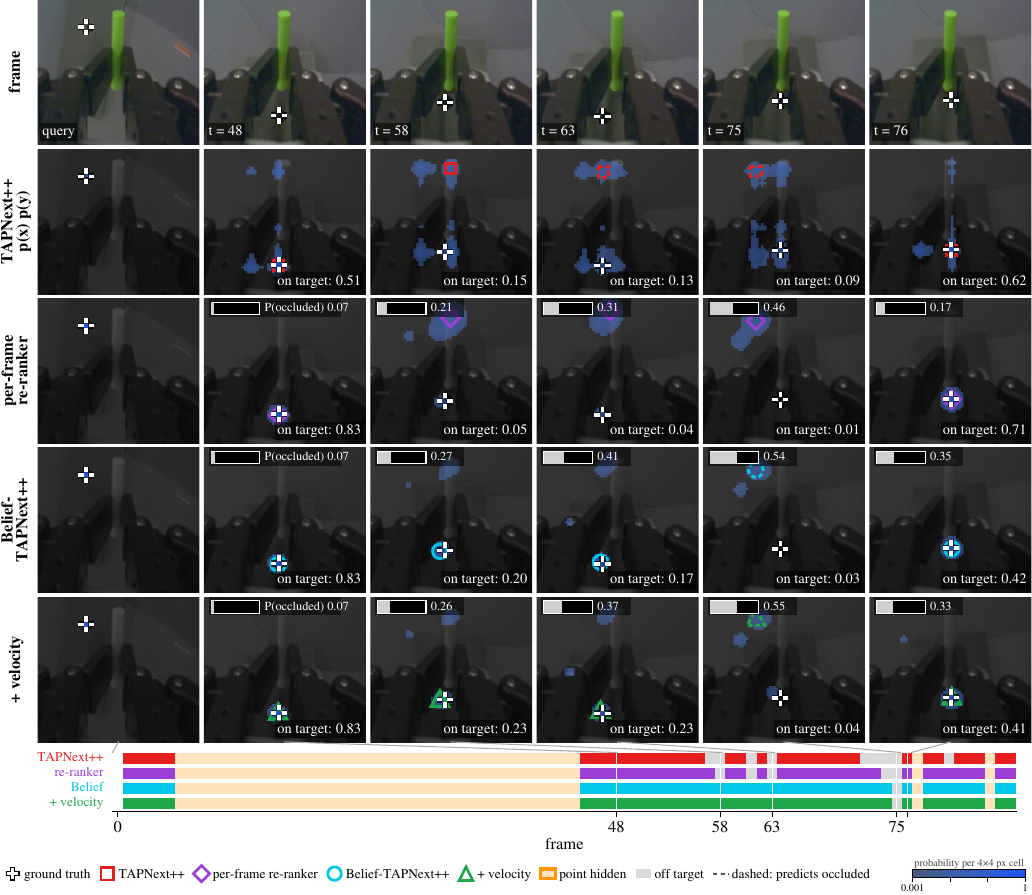}
\caption{\textbf{RoboTAP look-alike event 3}, as in~\cref{fig:supp:qual_robotap0}.}
\label{fig:supp:qual_robotap2}
\end{figure*}

\begin{figure*}[t]
\centering
\includegraphics[width=\linewidth]{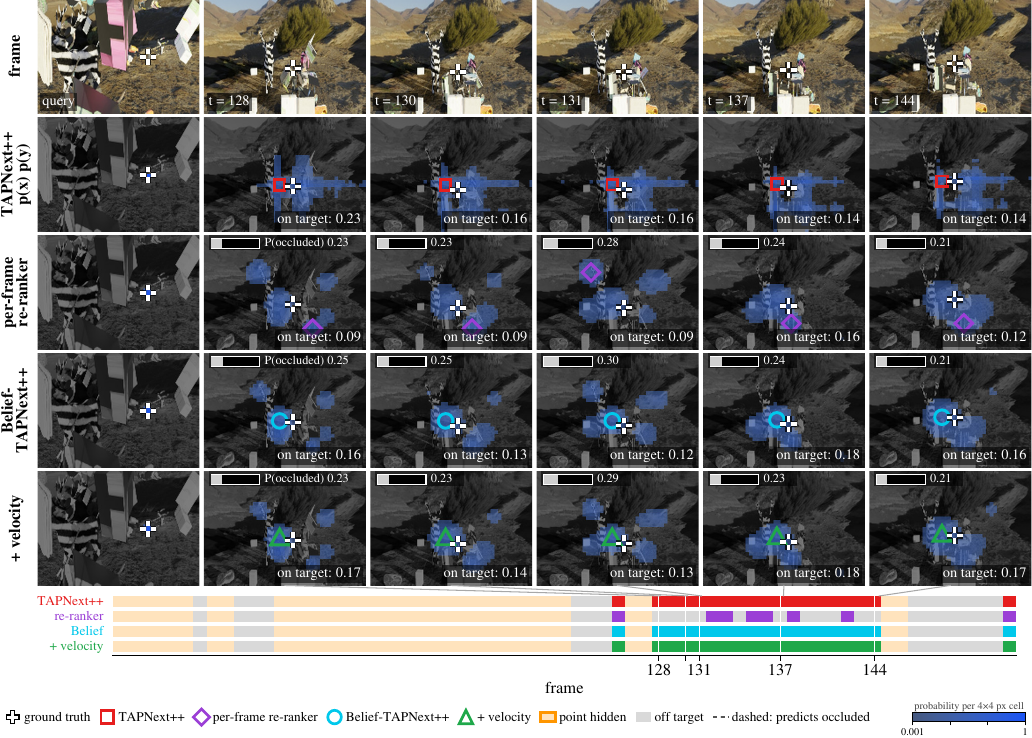}
\caption{\textbf{PointOdyssey look-alike event 1}, as in~\cref{fig:supp:qual_robotap0}.}
\label{fig:supp:qual_po0}
\end{figure*}

\begin{figure*}[t]
\centering
\includegraphics[width=\linewidth]{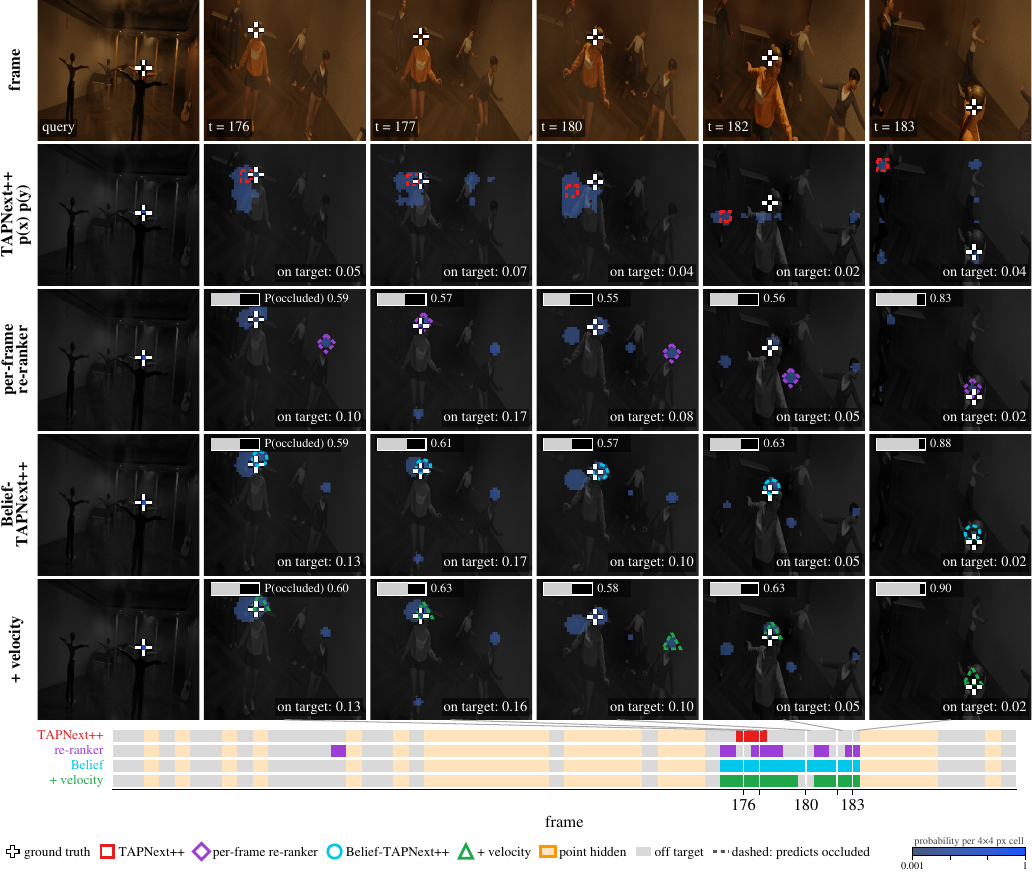}
\caption{\textbf{PointOdyssey look-alike event 2}, as in~\cref{fig:supp:qual_robotap0}.}
\label{fig:supp:qual_po1}
\end{figure*}

\begin{figure*}[t]
\centering
\includegraphics[width=\linewidth]{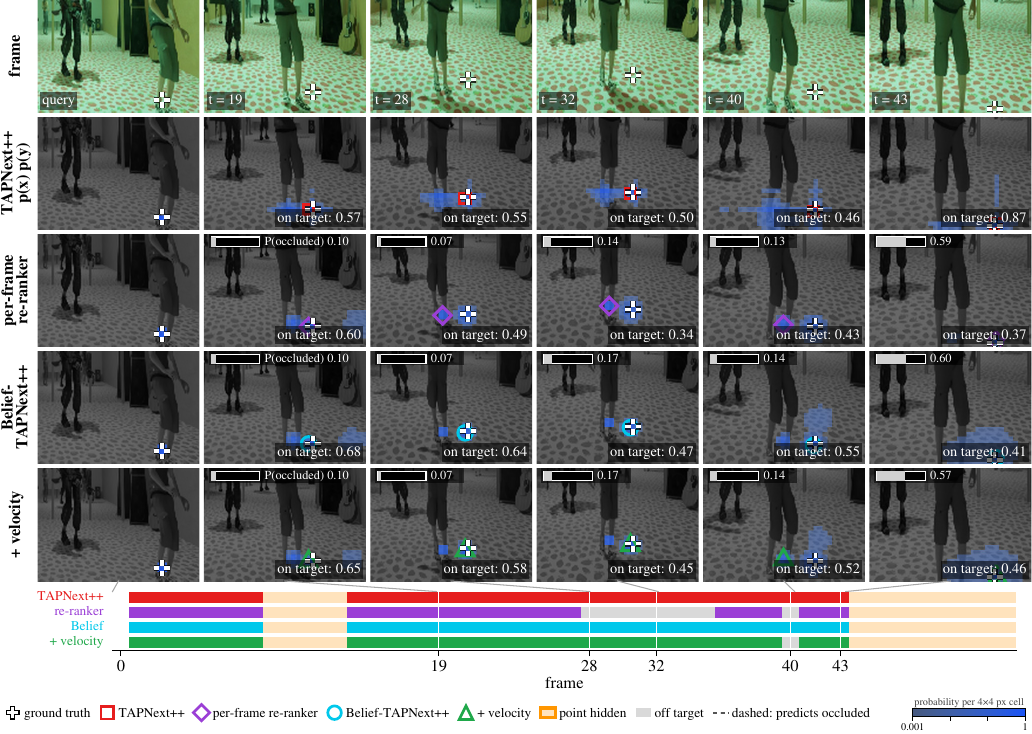}
\caption{\textbf{PointOdyssey look-alike event 3}, as in~\cref{fig:supp:qual_robotap0}.}
\label{fig:supp:qual_po2}
\end{figure*}

\paragraph{Look-alikes on existing benchmarks.}
\Cref{fig:supp:qual_robotap0,fig:supp:qual_robotap1,fig:supp:qual_robotap2,fig:supp:qual_po0,fig:supp:qual_po1,fig:supp:qual_po2} show six look-alike events, three on RoboTAP and three on PointOdyssey, with TAPNext++. In the RoboTAP events, once TAPNext++ follows the look-alike, its distribution keeps almost no mass on the target (\cref{sec:exp:analysis}). The belief keeps a second mode on the target and returns to it, so Belief-TAPNext++ is on target in 88, 74 and 82\,\% of the visible frames of the three RoboTAP queries, against 42, 4 and 64\,\% for TAPNext++.

\end{document}